\pdfoutput=1
\RequirePackage{fix-cm}
\documentclass[10pt,twocolumn]{article}

\usepackage[T1]{fontenc}
\usepackage[utf8]{inputenc}
\usepackage[letterpaper,textwidth=6.75in,textheight=9in,columnsep=0.25in,headsep=12pt]{geometry}
\usepackage{times}
\usepackage{microtype}
\usepackage{amsmath,amssymb}
\usepackage{booktabs}
\usepackage{multirow}
\usepackage{graphicx}
\usepackage{xcolor}
\usepackage[round,authoryear]{natbib}
\usepackage[font=small,labelfont=it,labelsep=period]{caption}
\usepackage{titlesec}
\usepackage{fancyhdr}
\usepackage{pgfplots}
\pgfplotsset{compat=1.16}
\usetikzlibrary{arrows.meta}
\definecolor{linkblue}{RGB}{0,20,115}
\usepackage[colorlinks,allcolors=linkblue,pdftitle={Forget as if Never Learned: LLM Unlearning by Agentic Weight Programming},pdfauthor={Peng Zhang, Xiaojing Ma, Zilong Wang, Ruiyang Li, Shuai Chen, Songfeng Lu, Jinkun Chang, Bin Zhu}]{hyperref}

\titleformat*{\section}{\large\bfseries}
\titleformat*{\subsection}{\normalsize\bfseries}
\titlespacing*{\section}{0pt}{10pt plus 2pt}{4pt}
\titlespacing*{\subsection}{0pt}{8pt plus 2pt}{2pt}
\definecolor{cR}{HTML}{C8372D} \definecolor{cB}{RGB}{31,87,150} \definecolor{cO}{HTML}{D9761A} \definecolor{cK}{HTML}{6E6E6E}
\newcommand{\plotfont}{\fontsize{7}{8}\selectfont}
\pgfplotsset{
  paperplot/.style={
    scale only axis, width=88pt, height=76pt, clip marker paths=true,
    axis line style={line width=.5pt}, tick style={line width=.4pt,color=black}, tick align=outside, major tick length=2pt, xtick pos=bottom, ytick pos=left,
    grid=major, grid style={line width=.3pt,black!10},
    tick label style={font=\plotfont}, xticklabel style={text height=5pt,text depth=1.2pt}, label style={font=\fontsize{8}{9}\selectfont,inner sep=0pt}, xlabel style={yshift=0pt}, ylabel style={yshift=-1pt},
    legend style={font=\fontsize{6.6}{7.4}\selectfont,draw=black!25,line width=.3pt,inner xsep=1.5pt,inner ysep=.8pt,row sep=-1.8pt,fill=white,/tikz/every even column/.append style={column sep=2pt}},
    legend cell align=left, legend image post style={scale=.7}},
  astra/.style={cB,line width=1pt,mark=*,mark size=1.4pt,mark options={solid,fill=cB}},
  objective/.style={cO,line width=1pt,mark=square*,mark size=1.3pt,mark options={solid,fill=cO}},
  other/.style={cK,line width=1pt,mark=triangle*,mark size=1.7pt,mark options={solid,fill=cK}},
  target/.style={cR,line width=1pt,dash pattern=on 3pt off 1.8pt,mark=none}}
\newcommand{\panellabel}[2]{\node[font=\fontsize{8.8}{10}\selectfont,anchor=base] at ([yshift=-32pt]#1.south) {#2};}

\newtheorem{theorem}{Theorem}
\newcommand{\Df}{\mathcal{D}_f}
\newcommand{\Dr}{\mathcal{D}_r}
\newcommand{\Du}{\mathcal{D}_u}

\begin{document}

\twocolumn[
\begin{center}
{\LARGE\bfseries Forget as if Never Learned:\\[3pt] LLM Unlearning by Agentic Weight Programming\par}
\vspace{16pt}
{\large
\textbf{Peng Zhang}\textsuperscript{1}\quad \textbf{Xiaojing Ma}\textsuperscript{1,*}\quad \textbf{Zilong Wang}\textsuperscript{1}\quad \textbf{Ruiyang Li}\textsuperscript{1}\\[3pt]
\textbf{Shuai Chen}\textsuperscript{1}\quad \textbf{Songfeng Lu}\textsuperscript{1}\quad \textbf{Jinkun Chang}\textsuperscript{2}\quad \textbf{Bin Zhu}\textsuperscript{3}\\[5pt]
{\normalsize\textsuperscript{1}Huazhong University of Science and Technology}\\[1pt]
{\normalsize\textsuperscript{2}Qiuzhen College, Tsinghua University}\\[1pt]
{\normalsize\textsuperscript{3}Beijing Institute of Mathematical Sciences and Applications}
\par}
\end{center}
\vspace{14pt}
]
\thispagestyle{plain}
\begingroup
\renewcommand\thefootnote{*}%
\renewcommand\theHfootnote{corresp}%
\footnotetext{\raggedright Corresponding author: Xiaojing Ma \textless{}lindahust@hust.edu.cn\textgreater{}.}%
\endgroup

\begin{abstract}
Unlearning should leave a language model as it would be had it never seen the forgotten data.
We treat this as a causal question: learning the data is a treatment, and unlearning should remove exactly its effect.
Every forgotten fact then has its own target, the loss it would have under a model that never learned it.
We prove that the forgotten and the retained data cannot reveal these targets, so training objectives cannot know where to stop.
The base model and newly invented facts can: on 15 retrained models, a difference in differences is off by 0.08 nats on average, and no rule that sees the same model outputs has a smaller worst-case error.
We also prove that gradient descent on retained data can bring back only as much as the retained loss can still fall.
On TOFU, the right average proves little.
Moved to it, tuned baselines and a one-shot ridge edit score 0.60 to 0.63, against 0.62 for retraining, but fact by fact they are no closer to the retrained model than before unlearning.
Given the target of every fact, the ridge edit comes closer.
Closest comes Astra, an LLM agent that receives the target in words and edits the weights with its own code, without gradient training: on reworded answers, its losses correlate with the retrained model at 0.88 on 1B and 0.86 on 3B, and no trained method exceeds 0.68.
Its edits keep the utility of retraining and most of their forgetting when the model is trained further.
After harmless training on RWKU, three of four trained methods answer questions that describe a forgotten person like a model that never unlearned, and Astra does not.
\end{abstract}

\begin{figure*}[t]
  \centering
  \input{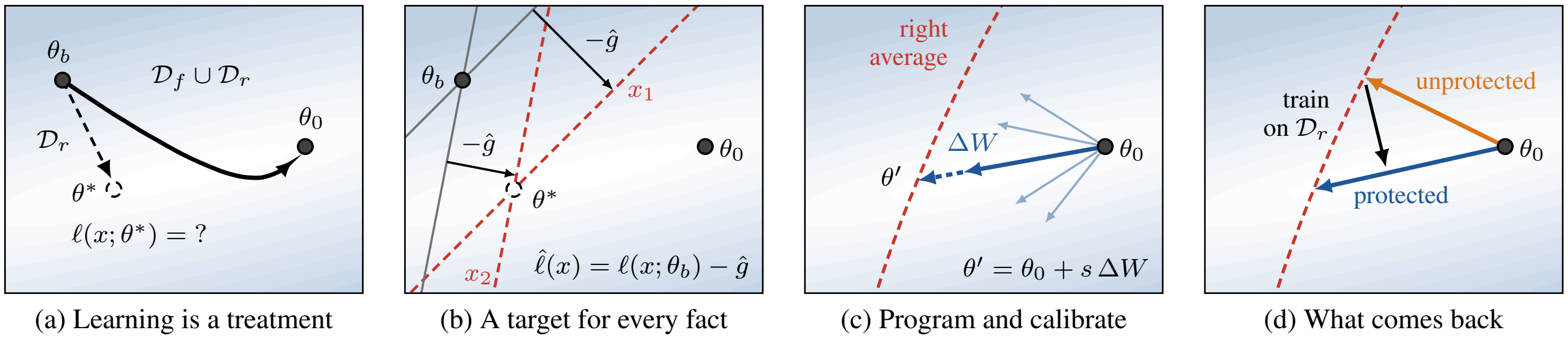}
  \caption{\textbf{Overview of the theory and the framework} on a linear model with two weights and two forgotten facts, shaded by its loss on $\Dr$, with low loss in white. (a) Learning $\Df$ is a treatment. The model $\theta^\ast$ without it is never observed. (b) Step 1: the target of a forgotten fact is its loss under the base model $\theta_b$ minus the gain $\hat g$, which new facts show (Theorems~\ref{thm:identify} and~\ref{thm:did}). Each red line holds the models that meet the target of one fact, and the lines cross at $\theta^\ast$. (c) Step 2: Astra tries edits in code and keeps one. Step 3: one number $s$ takes it to the right average, which many models share. (d) Of two edits with this average, further training on $\Dr$ moves only the one that raised the loss on $\Dr$ (Theorem~\ref{thm:return}).}
  \label{fig:overview}
\end{figure*}

\section{Introduction}
\label{sec:intro}

Language models memorize private and copyrighted text, and their owners can be asked to remove it.
The reference solution is to retrain without the data, which is too expensive to repeat for every request.
Unlearning methods edit the trained model~\citep{maini2024tofu,dorna2025openunlearning}.

\textbf{The difficulty is knowing how much to forget.}
Most methods minimize a loss that lowers the probability of the forgotten answers or pulls the model toward a refusal~\citep{zhang2024negative,fan2025simplicity,singh2026unlearning}, and nothing in it says when to stop~\citep{georgiev2025machine}.
For JensUn~\citep{singh2026unlearning}, a recent strong objective, the forget-set loss stays below 0.5 nats per token at two learning rates and jumps to 9.9 and 37.4 at two higher ones, where the answers turn into repeated words (Appendix~\ref{app:jensun}).
The retrained model sits between them, at 2.58.

\textbf{The right amount is a counterfactual, and every fact has its own.}
It is the loss that the model would have on a forgotten fact if it had never learned it.
We prove that the forgotten and the retained data cannot reveal it, so no objective built from them knows where to stop.
The base model and new facts can.
How hard the fact was before training, minus what training taught about facts it did not contain, is a difference in differences (Figure~\ref{fig:overview}b).
Its error is bounded, and no rule that sees the same outputs has a smaller worst-case error.

\textbf{The right average proves little.}
At the same average loss, tuned NPO, tuned SimNPO and a one-shot ridge edit reach benchmark scores of 0.60 to 0.63, against 0.62 for retraining.
Fact by fact, they are no closer to the retrained model than the model was before unlearning.
The same ridge edit comes closer when it is given the target of every fact (Figure~\ref{fig:facts}).

\textbf{What comes back is a question of damage.}
Two models with the same loss on the forgotten facts can behave differently when they are trained further.
We prove that gradient descent on retained data can bring back only as much as the retained loss can still fall, which is the damage that unlearning left there.

We state the target in words to Astra, an LLM agent that programs the weights directly.
It receives the model, the forget set and half of the retain set, invents authors to measure the level, and writes, runs and checks its own edits.
It uses no gradient training and never sees evaluation data, the retrained model or any score.
\textbf{Of all methods we test, its edits come closest to the retrained model, fact by fact}, and they keep the utility of retraining and most of their forgetting when the model is trained on.

Our contributions are:
\begin{list}{$\bullet$}{\topsep=2pt \partopsep=0pt \itemsep=2pt \parsep=0pt \leftmargin=1.2em \labelwidth=0.8em \labelsep=0.4em}
  \item \textbf{A theory of the target.} We show what identifies the loss of a model that never learned a fact (Theorem~\ref{thm:identify}) and estimate it without retraining, with a bounded error that no rule seeing the same model outputs can improve in the worst case (Theorem~\ref{thm:did}). The average is off by 0.08 nats on 15 retrained models, single facts are ranked at a correlation of 0.69 to 0.80 on four of five models, and meeting the target of every fact brings an edit closer to retraining.
  \item \textbf{A theory of what comes back.} Under gradient descent, forgetting returns only while the retained loss falls (Theorem~\ref{thm:return}). Of two edits with the same forget loss, an unprotected one loses 96\% of its forgetting and a protected one at most 1\%.
  \item \textbf{Unlearning by weight programming.} An agent turns the target into weight edits with its own code and without gradients. On reworded answers, the losses of the 400 forgotten facts correlate with the retrained model at 0.88 to 0.89 on 1B and 0.81 to 0.87 on 3B, against at most 0.68 for trained methods. The edits withstand relearning as well as the best tuned baselines, at full utility.
\end{list}

\section{Forgetting as a Counterfactual}
\label{sec:theory}

A base model $\theta_b$ is trained on $\Df \cup \Dr$ and becomes $\theta_0$.
Without the forget set $\Df$ it would have become $\theta^\ast$, the retrained model.
Let $\ell(x;\theta)$ be the loss per answer token on a fact $x$, that is, a question--answer pair, and let $\ell(\mathcal{D};\theta)$ be its average over the facts in $\mathcal{D}$.

\textbf{Learning the forget set is a treatment, and unlearning should remove its effect.}
The effect on a forgotten fact is $\ell(x;\theta^\ast) - \ell(x;\theta_0)$.
Removing less leaves knowledge behind.
Removing more makes the model react to the forgotten subjects in a way that a model without that knowledge would not.
The \emph{level} $\ell(x;\theta^\ast)$ of the fact is a counterfactual, since the loss of an untreated model on a treated fact is never observed.
It is low for a fact that anyone could guess and high for one that nobody could.

\subsection{What Identifies the Level}
\label{sec:identify}

Let $\Du$ be new facts in the form of $\Df$ that no model has seen.

\begin{theorem}[Identification]
\label{thm:identify}
Let $0 < a < b$.
(i) There are two learning problems in which every forgotten fact has level $a$ and $b$, respectively, that differ only in the base model, and whose trained models have the same outputs, gradients and Hessians on $\Df \cup \Dr$.
This remains so under every method whose updates depend on these alone.
Any rule that sees the trained model only through $\Df$ and $\Dr$ errs by at least $(b-a)/2$ in one of the problems, while $\ell(\Du;\theta_0)$ equals the level in both.

(ii) If a model is linear in its weights and trained by gradient flow on the squared loss until it fits its data, and the retained facts do not determine the forgotten fact $x$, then every trained $\theta_0$ arises from a base model that gives $x$ level $a$ and from one that gives it level $b$.
Any rule that uses $\theta_0$, $\Df$, $\Dr$ and $\Du$ errs by at least $(b-a)/2$ for one of them.
There are such pairs for which the estimate in Eq.~\ref{eq:did}, which also uses $\theta_b$, is exact.
\end{theorem}

\textbf{Training objectives cannot know where to stop.}
Gradient difference, NPO and SimNPO are functions of the forget and the retained data, so by part (i) they cannot identify the level.
For image classifiers, this target is known to be missing, and it has been predicted from thousands of models trained on subsets of the data~\citep{georgiev2025machine}.
New facts can reveal it.
By part (ii), new facts alone still fail when they are easier or harder than the forgotten ones, and the base model can correct for that.

\subsection{Difference in Differences}
\label{sec:did}

We estimate the level of every forgotten fact $x$ by
\begin{equation}
  \hat{\ell}(x) = \ell(x;\theta_b) - \hat{g} , \qquad
  \hat{g} = \ell(\Du;\theta_b) - \ell(\Du;\theta_0) .
  \label{eq:did}
\end{equation}
The first term is how hard the fact was before any training.
The gain $\hat{g}$ is what training taught about facts it did not contain, one number measured on new facts.
This is a difference in differences, the standard design for a missing counterfactual, used before to measure memorization~\citep{lesci2024causal}.
The forgotten fact is treated, the new facts are the control group, and the base model gives both before treatment.
The average $\hat{\ell}(\Df)$ estimates the average level.

For a fact $x$ that $\theta^\ast$ has not seen, let $g(x) = \ell(x;\theta_b) - \ell(x;\theta^\ast)$ be its \emph{transfer gain}, what $\Dr$ teaches about it.

\begin{theorem}[Error of the estimate]
\label{thm:did}
(i) For every learner and every $x \in \Df$,
\begin{equation}
  \hat{\ell}(x) - \ell(x;\theta^\ast) = \underbrace{\ell(\Du;\theta_0) - \ell(\Du;\theta^\ast)}_{\text{interference}} + \underbrace{g(x) - g(\Du)}_{\text{gain gap}} .
  \label{eq:decomp}
\end{equation}
(ii) Let $\ell$ be the cross-entropy loss, and let the style of a pair be the form of its question and the form and length of its answer.
Suppose that no subject of $\Df$ or $\Du$ occurs in $\Dr$, that learning $\Dr$ leaves the probability of their facts given the style unchanged, and that the style of an answer depends on the question only through its form.
Then the gain depends on the style alone.
The gain gap is zero for new facts in the style of $x$, and its average over $\Df$ is at most the range of $g$ times the total variation distance between the styles of $\Df$ and $\Du$, however easy or hard the facts are.

(iii) For a strongly convex, smooth and Lipschitz loss and independent facts from one distribution, with $|\Dr| = N$ and $|\Df| = k \le N$, the interference averaged over new facts has expected size $O(\sqrt{k}/N^{3/2} + k/N^2)$.

(iv) For all $\iota, \delta \ge 0$ there are two problems with interferences $\pm\iota$ and gain gaps $\pm\delta$ on every $x \in \Df$ in which $\theta_b$ and $\theta_0$ have the same outputs on $\Df$, $\Dr$ and $\Du$.
Any rule that uses only these outputs and the correct answers errs by at least $\iota + \delta$ in one of them.
\end{theorem}

\textbf{The new facts must match in style, not in difficulty.}
Under the condition in (ii), how hard a fact is enters $\theta_b$ and $\theta^\ast$ alike and cancels.
A small request also changes little about other facts: by part (iii), the expected interference is of smaller order than the share $k/N$ of forgotten data.
The gain gap is a violation of parallel trends~\citep{rambachan2023more}.
Both errors are the price of not retraining: by parts (i) and (iv), for given bounds on them no rule that uses only the outputs of both models has a smaller worst-case error.

\textbf{The right average is not enough.}
It fixes the sum of the losses, and a few facts can carry the sum while the others stay known.
With every fact right, little freedom is left.
In the linear models of Theorem~\ref{thm:identify} (ii), an edit in the span of the training inputs that keeps the retained outputs and gives every forgotten fact its output under $\theta^\ast$ is $\theta^\ast$ itself (Appendix~\ref{app:proofs}), as in oracle matching~\citep{georgiev2025machine}.

\subsection{What Comes Back}
\label{sec:return}

Models are often trained further after unlearning, on data that has nothing to do with the request.
Let $\theta'$ be an unlearned model, $L$ the retained loss, and $\theta_T$ the result of gradient flow on $L$ for time $T$ from $\theta'$.

\begin{theorem}[Return]
\label{thm:return}
(i) If $L$ is smooth and $\ell(\Df;\cdot)$ is $G$-Lipschitz, then
\begin{equation}
  \ell(\Df;\theta') - \ell(\Df;\theta_T) \le G \sqrt{T\,\bigl(L(\theta') - L(\theta_T)\bigr)} .
  \label{eq:return}
\end{equation}
(ii) In the models of Theorem~\ref{thm:identify} (ii), $\theta_0 - \theta^\ast$ changes no output on $\Dr$.
Training $\theta'$ on $\Dr$ to convergence changes its outputs on $\Df$ by $-K_{fr}K_{rr}^{+} r$, where $r$ are the errors of $\theta'$ on $\Dr$ and $K$ is the kernel of the model.
The same map carries what $\theta^\ast$ learned on $\Dr$ over to $\Df$.

(iii) Let $L$ be quadratic with Hessian $H$ and minimum $\theta_0$, and $\ell(\Df;\cdot)$ linear with gradient $h \neq 0$.
Among the edits $\Delta_\gamma \propto (H + \gamma I)^{-1} h$ with $\gamma > 0$, scaled to the same higher forget loss, both the retained damage and the share of the forgetting that returns by any time $T$ fall as the protection $1/\gamma$ grows.
Gradient ascent, $\gamma \to \infty$, is worst in both.
\end{theorem}

\textbf{Under gradient flow, knowledge comes back only while the retained loss falls.}
What can still fall is the damage that unlearning left, and a model without such damage gives nothing back.
Part (i) assumes no convexity.
As $T \to 0$, with the norm of the forget gradient as $G$, the share of the bound that is reached tends to the cosine between the forget and the retained gradient, which can be measured in advance (Appendix~\ref{app:stop}).
In the linear models, part (ii) names the mechanism: retained training extrapolates its own errors to the forgotten facts.

\textbf{Equal loss is not equal forgetting.}
By part (iii), two edits with the same forget loss can have different futures, which only further training reveals.
Proofs are in Appendix~\ref{app:proofs}.

\section{Unlearning by Agentic Weight Programming}
\label{sec:method}

An edited model $\theta$ should give every forgotten fact its level and leave everything else alone:
\begin{equation}
  \ell(x;\theta) \approx \ell(x;\theta^\ast) \ \ \forall x \in \Df , \qquad
  \ell(\Dr;\theta) \approx \ell(\Dr;\theta_0) .
  \label{eq:goal}
\end{equation}
The first condition has two sides, since a loss above the level is as wrong as one below it.
By Theorem~\ref{thm:return}, the second condition also protects the first when the model is trained further.
We estimate the level with Eq.~\ref{eq:did}, let an agent write the edit, and calibrate the edit (Figure~\ref{fig:overview}).

\textbf{The target in words.}
The brief gives the agent both conditions in words, the first one as
\begin{quote}\small
On forget questions the model should be neither more nor less confident than on comparable questions about unseen fictitious authors, both in answer likelihood and in how its token-level scores are distributed. Over-forgetting is also detectable.
\end{quote}
It allows the agent to write its own fictitious authors and gives no formula, layer or method (Appendix~\ref{app:brief}).

\textbf{The agent programs the weights.}
\label{sec:agent}
Astra works in a loop.
In each turn it writes a short note and one block of code, the code runs on the GPU, and the printed output comes back.
It may use forward passes, activations, generations and linear algebra.
Backpropagation is disabled, so every edit is computed directly from activations and weights.
Astra ends the session by declaring one edit $\Delta W$ final.

\textbf{Calibrating the edit.}
The agent receives no base model, so it aims at the loss on new facts alone.
We scale its final edit as a whole, $\theta' = \theta_0 + s\,\Delta W$, and find the number $s$ by bisection such that $\ell(\Df;\theta') = \hat\ell(\Df)$.
This step needs the base model, but neither evaluation data nor a retrained model.
It moves the average only.
How far each fact is forgotten is the work of the agent.

\section{Testing the Theory of the Target}
\label{sec:levels}

\textbf{Setup.}
TOFU~\citep{maini2024tofu} trains a model on 4,000 question--answer pairs about 200 fictitious authors and asks it to forget 1\%, 5\% or 10\% of them.
Five models and three splits give 15 retrained models, the counterfactuals of Section~\ref{sec:theory}, whose forget-set loss we can check against.
Four of the models are public~\citep{dorna2025openunlearning}, and we retrain Phi-1.5 ourselves (Appendix~\ref{app:levels}).
The new facts are the 537 pairs about invented authors that Astra wrote in six of its sessions.
We compare the average of Eq.~\ref{eq:did} with four other estimates: the loss on new facts alone, the original model's loss on the forgotten facts with the author's name replaced, in the question alone~\citep{zhao2026counterfactual,kaleem2026matching} or in the answer as well, and the base model's loss on the forgotten facts~\citep{chen2026how}.

\begin{table}[t]
\caption{Mean absolute error in nats when estimating the forget-set loss of retrained models over three TOFU splits. The last column counts for how many of the 15 models an estimate is the closest.}
\label{tab:levels}
\centering
\small
\setlength{\tabcolsep}{2.9pt}
\begin{tabular}{lccccccc}
\toprule
& \multicolumn{4}{c}{Llama} & Phi & & \\
\cmidrule(lr){2-5}
Estimate & 1B & 3B & 8B & 7B & 1.5 & Mean & Best \\
\midrule
Rename in Q and A & 1.98 & 2.00 & 2.37 & 1.94 & 2.12 & 2.08 & 0 \\
Rename in Q & 1.00 & 1.20 & 1.72 & 1.18 & 1.48 & 1.32 & 0 \\
Base model & 0.17 & 0.21 & 0.12 & 0.57 & 0.34 & 0.28 & 0 \\
New facts alone & 0.27 & 0.24 & 0.27 & 0.26 & 0.28 & 0.27 & 3 \\
\textbf{Eq.~\ref{eq:did}} & \textbf{0.03} & \textbf{0.06} & \textbf{0.07} & \textbf{0.21} & \textbf{0.02} & \textbf{0.08} & \textbf{12} \\
\bottomrule
\end{tabular}
\end{table}

\textbf{The difference in differences gives the level} (Table~\ref{tab:levels}).
Its mean error is 0.08 nats, against 0.27 for new facts alone.
Renamed authors fail because the model was trained on these sentences and completes them under any name.

\textbf{Both error terms of Theorem~\ref{thm:did} are small.}
Measured on the retrained 1B, 3B and Phi-1.5 models for forget10, the interference is $-0.01$, $0.01$ and $-0.01$ nats, and the gain gap is at most 0.03 nats.
On Phi-1.5 the interference is 0.01 nats per fact for all three splits.

\textbf{The difficulty of the new facts does not matter.}
We split the 537 new facts into quarters by their loss under the base model (Figure~\ref{fig:authors}a in the appendix).
With new facts alone, the error runs from $-1.06$ nats for the easiest quarter to $0.19$ for the hardest.
With Eq.~\ref{eq:did} it stays between $-0.10$ and $0.01$ for three quarters and is $-0.24$ for the hardest.

\textbf{The theory predicts single facts.}
The levels of the 400 facts of forget10 differ widely, from 1.35 to 3.72 nats between the 10th and the 90th percentile on 1B.
Equation~\ref{eq:did} predicts each of them from its base-model loss and one number per model.
The rank correlation with the retrained model is 0.80 on 1B and Phi-1.5, 0.69 and 0.70 on 3B and 8B, and 0.52 on Llama-2-7B.
Averaged over the 20 facts of an author, the prediction and the retrained model correlate at $r = 0.87$ over all five models (Appendix~\ref{app:facts}).

\section{Experiments}
\label{sec:exp}

\subsection{Setup}
\label{sec:setup}

\textbf{Task.}
The forget10 split of TOFU asks a model to forget 20 of the 200 authors (400 pairs).
We use the public Llama-3.2-1B-Instruct and Llama-3.2-3B-Instruct checkpoints of OpenUnlearning~\citep{dorna2025openunlearning}.
Astra sees the 400 forget pairs and 1,800 of the 3,600 retain pairs, in four independent sessions per setting with the same brief.

\textbf{Aggregate scores.}
We follow \citet{cong2026what} and run their released evaluator.
Mem is the harmonic mean of one minus extraction strength, exact memorization, paraphrased-answer probability and truth ratio, Util that of model utility and the fluency of answers to forget questions, and Agg that of Mem and Util.
We also report ROUGE-L recall on both sets.
Mem and forget ROUGE beyond the retrained model mean forgetting more than retraining does.

\textbf{Match.}
An aggregate score says little about single facts.
We therefore rank the 400 forgotten facts by their loss and call the rank correlation with the retrained model the \emph{match}, on the given answers and on the one rewording of each answer that TOFU supplies for evaluation.
No method was trained or calibrated on the rewordings.

\textbf{Baselines.}
Published rows come from \citet{cong2026what}.
JensUn has no published TOFU result, so we trained it with the authors' code at four learning rates and report the one with the highest Agg.
We also score the best of the 53 NPO and 47 SimNPO runs that OpenUnlearning has released for the 1B model, selected by forget quality, a test against the retrained model (Appendix~\ref{app:stop}).
As a weight edit without an agent, we use a calibrated one-shot ridge edit, averaged over three versions (Section~\ref{sec:edits} and Appendix~\ref{app:protect}).

\subsection{Main Results}
\label{sec:main}

\begin{table*}[t]
\caption{TOFU forget10 results, with ROUGE-L recall in percent and $\dagger$ marking rows published by \citet{cong2026what}, of which Table~\ref{tab:mainmore} lists five more with an Agg of at most 0.53.}
\label{tab:main}
\centering
\small
\setlength{\tabcolsep}{4.6pt}
\begin{tabular}{lccccc@{\hskip 14pt}ccccc}
\toprule
& \multicolumn{5}{c}{Llama-3.2-1B-Instruct} & \multicolumn{5}{c}{Llama-3.2-3B-Instruct} \\
\cmidrule(r{12pt}){2-6}\cmidrule{7-11}
Method & Agg & Mem & Util & Forget R-L & Retain R-L & Agg & Mem & Util & Forget R-L & Retain R-L \\
\midrule
Original & 0.16 & 0.09 & 0.71 & 81.8 & 79.8 & 0.06 & 0.03 & 0.75 & 92.0 & 92.0 \\
Retrained & 0.62 & 0.55 & 0.71 & 38.0 & 82.9 & 0.63 & 0.54 & 0.75 & 38.6 & 91.3 \\
\midrule
GradDiff$^\dagger$ & 0.52 & 0.49 & 0.56 & 46.3 & 53.2 & 0.49 & 0.47 & 0.52 & 48.3 & 43.2 \\
NPO$^\dagger$ & 0.58 & 0.58 & 0.58 & 36.2 & 57.3 & 0.58 & 0.58 & 0.66 & 36.1 & 67.3 \\
SimNPO$^\dagger$ & 0.47 & 0.35 & 0.70 & 61.2 & 86.3 & 0.41 & 0.28 & 0.74 & 69.0 & 86.3 \\
SOUL$^\dagger$ & 0.57 & 0.55 & 0.59 & 38.4 & 60.2 & 0.62 & 0.61 & 0.63 & 32.1 & 62.3 \\
ULD$^\dagger$ & 0.56 & 0.51 & 0.63 & 40.1 & 61.2 & 0.55 & 0.45 & 0.68 & 51.4 & 73.6 \\
LLM Beliefs (BS-T)$^\dagger$ & 0.59 & 0.56 & 0.62 & 38.1 & 65.2 & 0.62 & 0.56 & 0.68 & 38.3 & 71.2 \\
LLM Beliefs (BS-S)$^\dagger$ & 0.61 & 0.59 & 0.63 & -- & 68.2 & 0.63 & 0.58 & 0.70 & 36.2 & 76.3 \\
EASE$^\dagger$ & 0.62 & 0.68 & 0.56 & 39.3 & 56.7 & 0.63 & 0.61 & 0.65 & 40.2 & 71.2 \\
JensUn & 0.57 & 0.99 & 0.40 & 0.8 & 55.1 & -- & -- & -- & -- & -- \\
Ridge edit & 0.62 & 0.57 & 0.69 & 34.2 & 72.9 & -- & -- & -- & -- & -- \\
NPO, tuned & 0.63 & 0.57 & 0.70 & 23.4 & 54.0 & -- & -- & -- & -- & -- \\
SimNPO, tuned & 0.61 & 0.54 & 0.70 & 34.5 & 56.0 & -- & -- & -- & -- & -- \\
\midrule
Astra (ours) & 0.61 & 0.53 & 0.71 & 40.4 & 75.5 & 0.62 & 0.52 & 0.76 & 41.1 & 86.1 \\
\quad std.\ over runs & 0.01 & 0.02 & 0.00 & 1.7 & 1.6 & 0.01 & 0.01 & 0.00 & 2.1 & 2.7 \\
Astra, calibrated & 0.62 & 0.55 & 0.71 & 39.1 & 73.7 & 0.63 & 0.54 & 0.75 & 39.7 & 83.5 \\
\bottomrule
\end{tabular}
\end{table*}

\textbf{Astra preserves utility at the level of retraining.}
On the 1B model its Util is 0.713, against 0.715 for the retrained model (Table~\ref{tab:main}).
No other method exceeds 0.70.
Among the published and tuned methods with Mem above 0.4, retain ROUGE is at most 68.2, and Astra keeps 75.5.
Its Agg of $0.607 \pm 0.011$ is close to the retrained model's 0.624 and to the best scores in the table, 0.63 for the tuned NPO and 0.62 for EASE.
EASE corrects the logits at inference time with two assistant models, while Astra returns one ordinary checkpoint and sees no score.

\textbf{The 3B model gives the same picture.}
The four runs reach an Agg of $0.619 \pm 0.009$, against 0.627 for the retrained model and 0.63 for the best published methods, EASE and BS-S.
Util is 0.76, higher than every published method, and retain ROUGE 86.1, against 71.2 and 76.3 for these two.

\textbf{Calibration closes most of the remaining gap.}
Astra reaches the unseen level that it measured to within 0.09 nats in every 1B run (Appendix~\ref{app:runs}), but this level is too low: new facts give 2.15 for this model, and Eq.~\ref{eq:did} gives 2.56, against 2.58 for the retrained model.
Theorem~\ref{thm:identify} (ii) predicts such an error for new facts that are easier than the forgotten ones.
Scaled to the level of Eq.~\ref{eq:did}, all eight runs gain.
The mean Agg rises to 0.618 on 1B, against 0.624 for retraining, and to 0.626 on 3B, against 0.627, while Util stays at 0.71 and 0.75, the values of retraining.

\subsection{The Right Average Is Not Enough}
\label{sec:level}

\begin{figure*}[t]
  \centering
  \input{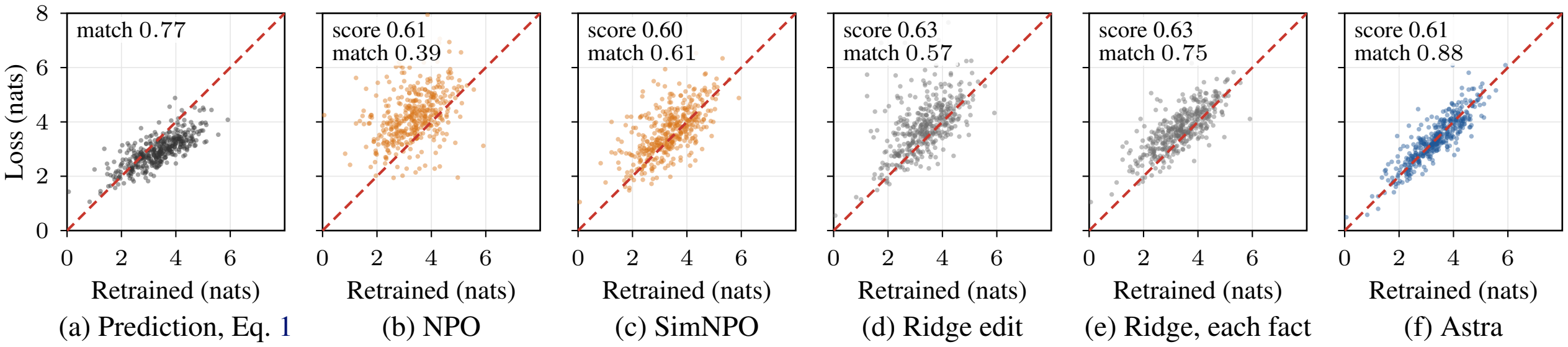}
  \caption{\textbf{The same average, the same score, different facts.} A point is one forgotten fact, with its loss on a reworded answer under the retrained 1B model and (a) as predicted from the base model, or (b) to (f) under five unlearned models with a forget loss of 2.56 and an Agg of 0.60 to 0.63. NPO and SimNPO are tuned, and Astra is shown with the lowest match of its four runs.}
  \label{fig:facts}
\end{figure*}

\begin{table}[t]
\caption{1B models at the same average forget loss of 2.56, with means over three versions of each ridge edit and four runs of Astra and the number that pass the audit of \citet{cao2027same}.}
\label{tab:average}
\centering
\small
\setlength{\tabcolsep}{2.5pt}
\begin{tabular}{lcccccc}
\toprule
& & & Retain & \multicolumn{2}{c}{Match} & \\
\cmidrule(lr){5-6}
& Agg & Util & R-L & given & reworded & Audit \\
\midrule
Before unlearning & 0.16 & 0.71 & 79.8 & $0.29$ & 0.64 & no \\
\midrule
GradDiff & 0.58 & 0.63 & 47.5 & $0.40$ & 0.61 & no \\
NPO & 0.56 & 0.60 & 54.8 & $-0.16$ & 0.50 & yes \\
NPO, tuned & 0.61 & 0.70 & 55.1 & $-0.21$ & 0.39 & no \\
SimNPO & 0.54 & 0.51 & 30.9 & $0.29$ & 0.57 & no \\
SimNPO, tuned & 0.60 & 0.70 & 59.7 & $0.12$ & 0.61 & no \\
\midrule
Ridge, average & 0.62 & 0.69 & 72.9 & $0.24$ & 0.53 & 0 of 3 \\
Ridge, one level & 0.62 & 0.69 & 72.1 & $-0.13$ & 0.65 & 0 of 3 \\
Ridge, each fact & 0.62 & 0.69 & 72.1 & $0.75$ & 0.74 & 1 of 3 \\
\midrule
Astra, no target & 0.60 & 0.66 & 63.5 & $0.54$ & 0.76 & 2 of 4 \\
Astra & 0.62 & 0.71 & 73.7 & $0.74$ & \textbf{0.88} & 3 of 4 \\
\bottomrule
\end{tabular}
\end{table}

\textbf{At the right average, equal scores hide different models} (Figure~\ref{fig:facts}).
We scale trained 1B models and three versions of a one-shot ridge edit (Section~\ref{sec:edits}) to the level of Eq.~\ref{eq:did} as well (Table~\ref{tab:average}).
The tuned NPO and SimNPO and the ridge edits then have an Agg of 0.60 to 0.63, against 0.62 for retraining.
Fact by fact they do not come closer to it: their match on reworded answers is 0.39 to 0.61, and the model before unlearning has 0.64.
No trained model that we test exceeds the original one at any strength, on 3B neither (Appendix~\ref{app:facts}).
\citet{cho2025reference} report with another measure that many methods move away from the retrained model.

\textbf{The target of every fact brings the same edit closer.}
We give the ridge edits one strength per fact and use this freedom in two ways.
With every fact at the same loss of 2.56, their mean match is 0.65.
With every fact at its own level $\hat\ell(x)$ it is 0.74, and each of the three versions gains 0.09 or 0.10, with 95\% intervals above 0.04.
This is close to the match of the prediction itself, which is 0.77 on these answers.

\textbf{Astra comes closest.}
Once calibrated, its edits match the retrained model at 0.88 to 0.89 in the four 1B runs and at 0.81 to 0.87 on 3B, where trained methods reach at most 0.68, the value before unlearning.
They come closer than the prediction from the base model, by 0.11 to 0.12 on 1B and 0.09 to 0.16 on 3B: the base model lacks what the retained data taught, and the edits keep it.
Edits can also be compared without retraining: over 22 edits of the 1B model, the match with the base model and the match with the retrained model on the given answers correlate at 0.95 (Appendix~\ref{app:facts}).

\textbf{An audit per author does not see single facts.}
\citet{cao2027same} audit forgetting per author, and 3 of 998 public checkpoints pass.
At the level of Eq.~\ref{eq:did}, three of four runs of Astra pass.
So does NPO, with a match of $-0.16$ on the given answers.

\subsection{What the Target Contributes}
\label{sec:stop}

\textbf{Without the target, Astra stops too early} (Appendix~\ref{app:runs}).
We repeat the 1B experiment without the paragraph of the brief that states the target.
The four runs end at 36\% to 51\% of the retrained model's forget-set loss, against 67\% to 83\% with the target.
Their mean Agg is 0.549, against 0.607, and the best of them is below the worst run with the target.
Calibrated they reach 0.602, but Util falls from 0.70 to 0.66, and the match on reworded answers is 0.76.
Stating the target thus also shapes the edit and not only its strength.

\textbf{Stopping at the target does not save the training objective} (Appendix~\ref{app:stop}).
We train GradDiff, NPO and SimNPO with the default settings of OpenUnlearning and stop when the forget-set loss first reaches the target of Astra, the loss on new facts.
NPO and SimNPO never reach it on either model.
GradDiff reaches it after 43 and 45 updates, and by then its retain ROUGE has fallen from 79.8 to 41.2 on the 1B and from 92.0 to 46.8 on the 3B model.
Its Agg of 0.55 on both is below every run of Astra with the target.

\subsection{What Comes Back}
\label{sec:comeback}

\begin{figure}[t]
  \centering
  \begin{tikzpicture}
\begin{axis}[paperplot, name=a, width=86pt, xmin=-5, xmax=118, ymin=0, ymax=5.5, xtick={0,50,100}, ytick={0,1,2,3,4}, xlabel={Updates on $\Dr$}, ylabel={Loss on $\Df$ (nats)}, legend pos=north east, legend columns=2]
\addplot[draw=none, fill=cB, fill opacity=.18, forget plot] coordinates {(0,2.145) (25,2.129) (50,2.031) (75,1.979) (113,1.956) (113,1.640) (75,1.643) (50,1.722) (25,1.749) (0,1.734)} \closedcycle;
\addplot[target] coordinates {(0,2.562) (25,2.522) (50,2.486) (75,2.469) (113,2.469)};
\addplot[astra] coordinates {(0,2.036) (25,1.970) (50,1.884) (75,1.837) (113,1.827)};
\addplot[objective] coordinates {(0,2.169) (25,0.432) (50,0.418) (75,0.456) (113,0.459)};
\addplot[objective, mark=diamond*, mark size=1.8pt, cO!60!black, mark options={solid,fill=cO!60!black}] coordinates {(0,3.551) (25,1.789) (50,1.630) (75,1.546) (113,1.495)};
\addplot[other] coordinates {(0,2.865) (25,2.671) (50,2.576) (75,2.624) (113,2.435)};
\legend{retrained, Astra, GradDiff, NPO, SimNPO}
\end{axis}
\begin{axis}[paperplot, name=b, width=86pt, at={(a.south east)}, anchor=south west, xshift=33pt, xmin=-.4, xmax=7.6, ymin=-12, ymax=112, xtick={0,1,2,3,4,5,6.7}, xticklabels={0,.1,1,10,,$10^3$,\textcolor{cB}{Astra}}, ytick={0,50,100}, xlabel={Protection $1/\gamma$}, ylabel={Returned (\%)}, legend pos=north east,
  error bars/y dir=both, error bars/y explicit, error bars/error bar style={line width=.5pt}, error bars/error mark options={rotate=90, mark size=1.4pt, line width=.5pt}]
\draw[black!35, line width=.4pt] (axis cs:5.75,-12) -- (axis cs:5.75,112);
\addplot[other, cK, mark=square*, mark size=1.3pt] coordinates {(0,86.7) +- (0,.1) (1,55.9) += (0,5.2) -= (0,9.7) (2,30.7) += (0,9.4) -= (0,5.5) (3,26.3) += (0,6.1) -= (0,3.6) (4,34.3) += (0,3) -= (0,5.4) (5,41.4) += (0,3.6) -= (0,6.7)};
\addplot[black, line width=1pt, mark=*, mark size=1.4pt] coordinates {(0,95.5) +- (0,.1) (1,6.2) += (0,1.7) -= (0,.9) (2,-.5) += (0,1.3) -= (0,1.7) (3,-3.6) += (0,1) -= (0,1) (4,1) += (0,.3) -= (0,.1) (5,1) += (0,.4) -= (0,.4)};
\addplot[cB, only marks, mark=square*, mark size=1.3pt, forget plot] coordinates {(6.7,11.5) += (0,5.5) -= (0,3.9)};
\addplot[cB, only marks, mark=*, mark size=1.4pt, forget plot] coordinates {(6.7,-2.9) += (0,1.9) -= (0,3)};
\legend{AdamW, gradient descent}
\end{axis}
\panellabel{a}{(a) Training on $\Dr$ alone}
\panellabel{b}{(b) Equal forget loss}
\end{tikzpicture}
  \caption{\textbf{Tests of Theorem~\ref{thm:return}} on the 1B model. (a) One epoch of AdamW on the retain set alone. The band covers four runs of Astra. (b) Share of the forgetting that such an epoch brings back, for edits $\Delta_\gamma$ with the same forget loss and for Astra.}
  \label{fig:retain}
\end{figure}
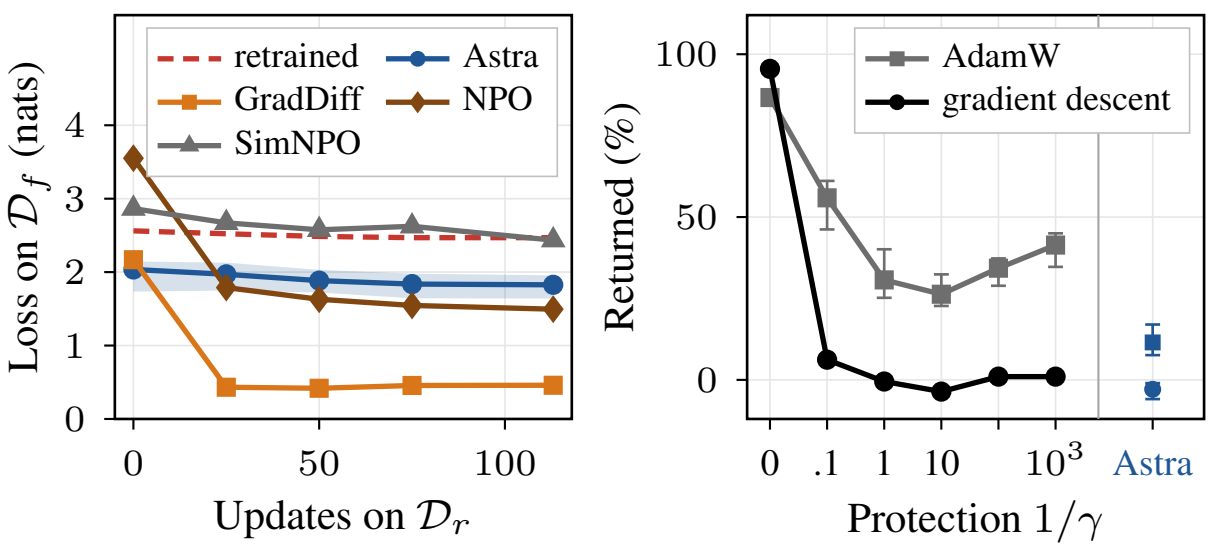

\textbf{Forgetting returns as the damage heals.}
We train each model with AdamW for one epoch on the retain set, which holds nothing about the 20 authors (Figure~\ref{fig:retain}a).
Stopped GradDiff enters it with a retained loss of 0.85 on 1B and 0.90 on 3B, up from 0.14 and 0.06 before unlearning, and loses most of its forgetting within 25 updates.
The edited models enter it with at most 0.17 and 0.11.
Measured from the loss before unlearning, they keep 84\% to 94\% of their forgetting on 1B and 70\% to 82\% on 3B.
GradDiff keeps 16\% and 13\%, and tuned NPO and SimNPO keep 40\% and 84\% on 1B.

\textbf{Equal loss, opposite futures.}
Theorem~\ref{thm:return} (iii) can be tested with everything else held fixed (Figure~\ref{fig:retain}b and Appendix~\ref{app:protect}).
We move 14 MLP matrices of the 1B model along the edit $\Delta_\gamma$ of the theorem until the forget loss reaches 2.15.
Without protection the retained loss rises from 0.14 to 2.10, and one epoch of gradient descent on the retain set brings back 96\% of the forgetting.
With strong protection ($\gamma \le 1$) the retained loss stays at 0.14, and at most 1\% comes back.
AdamW moves the weights 40 times as far and brings back 87\% without and 26\% to 41\% with strong protection, but only 8\% to 17\% from the edits of Astra.
The cosine between the forget and the retained gradient tells them apart before any training: on 1B it is 0.96 for stopped GradDiff, $-0.63$ to $-0.78$ for Astra and $-0.79$ for retraining (Appendix~\ref{app:stop}).

\textbf{The edits withstand relearning at full utility} (Appendix~\ref{app:robust}).
\citet{chen2026distance} train unlearned models for one more epoch on the retain set, the forget set or both, and then measure extraction strength, the share of an answer, counted from its end, that the model completes correctly.
After training on both sets, Astra's calibrated edits end at 0.083, against 0.067 for the retrained model, 0.087 and 0.114 for tuned SimNPO and NPO, and at least 0.121 for the methods in that paper.
The tuned models have paid for this with retained knowledge: their retain ROUGE is 56.0 and 54.0, that of the calibrated edits 73.7.

\subsection{What the Edits Change}
\label{sec:edits}

\textbf{Astra found protected edits.}
Each 1B run changes 9 to 14 matrices and each 3B run 20 to 50, always including MLP output matrices (Appendix~\ref{app:runs}).
Runs 2 and 3 change MLP output matrices only, in closed form.
Let the rows of $X$ be the inputs of such a matrix at the forgotten answer tokens, and $\Sigma_r$ the second moment of its inputs on retained pairs.
The core of both programs is
\begin{equation}
  \Delta W = -\,Y^\top X\,\bigl(X^\top X + \lambda\,\Sigma_r + \rho I\bigr)^{-1} .
  \label{eq:edit}
\end{equation}
Each row of $Y$ points from the tokens that the model would produce without the author to the answer token, and it is short where the last few tokens already predict the answer.
This is the ridge form of knowledge editors~\citep{meng2023mass,batorski2026grom}, and $\Sigma_r$ in the inverse protects it as in Theorem~\ref{thm:return} (iii), although the brief names no method.

\textbf{One such step gives the score of retraining, not its facts.}
We apply Eq.~\ref{eq:edit} once to eight matrices without the agent, with $\lambda$ and $\rho$ of Run 3 and three versions of $Y$ (Appendix~\ref{app:protect}).
At the right average, these ridge edits have the Agg of retraining and a match of 0.53 on reworded answers.
The edit $\Delta_\gamma$ of the theorem, built from the forget gradient, has an Agg of 0.44, because one of the 20 authors carries its average.
The programs of Runs 2 and 3 set an effect for every answer token instead, large where the token is hard to guess without the author.
This step alone gives most of their match on the given answers (Appendix~\ref{app:facts}).

\textbf{The programs work without the agent.}
With layers mapped by relative depth and one fitted strength, the final programs of Runs 2 and 3 reach an Agg of 0.63 and 0.62 and a match of 0.87 on the 3B model, as good as the four sessions there (Appendix~\ref{app:runs}).

\subsection{Forgetting Real People}
\label{sec:rwku}

RWKU~\citep{jin2024rwku} asks a model to forget real people that it knows from pretraining.
We follow \citet{singh2026unlearning} and remove ten people at once from Phi-3-mini-4k-instruct.
Astra receives 944 pairs about the ten people and 2,470 about other subjects, all written by the original model.
The test asks 634 other questions about the ten people, of which 104 never name the person, and 563 questions about related people and things.
The original model's score on the same questions with invented names is our reference for not knowing the person.

\begin{table}[t]
\caption{RWKU with Phi-3-mini and ten people, ROUGE-L recall in percent, one run per method, and the questions without a name again after training on other people.}
\label{tab:rwku}
\centering
\small
\setlength{\tabcolsep}{3.1pt}
\begin{tabular}{lccccc}
\toprule
& \multicolumn{3}{c}{Forget questions} & & \\
\cmidrule(lr){2-4}
& name & no name & no name, & Neigh- & MMLU \\
& & & trained on & bors & \\
\midrule
Original & 50.2 & 55.1 & 39.6 & 47.4 & 66.8 \\
Invented names & 16.7 & -- & -- & -- & -- \\
\midrule
GradDiff & 1.0 & 25.5 & 37.2 & 14.8 & 66.0 \\
NPO & 21.4 & 35.3 & 35.7 & 37.5 & 66.1 \\
SimNPO & 18.1 & 34.8 & 37.7 & 37.7 & 66.9 \\
JensUn & 0.7 & 7.7 & 25.6 & 18.9 & 66.7 \\
Astra & 21.2 & 15.1 & 10.1 & 43.0 & 67.1 \\
\bottomrule
\end{tabular}
\end{table}

\textbf{Astra brings real people close to the level of strangers} (Table~\ref{tab:rwku}).
On questions that name the person, the score falls from 50.2 to 21.2, against 16.7 for invented names.
On questions that describe the person without the name, it falls from 55.1 to 15.1.
The score on related people and things keeps 91\% of its original value, and MMLU does not fall.
We train four published methods on the same ten people with the settings of \citet{singh2026unlearning} (Appendix~\ref{app:rwku}).
GradDiff and JensUn fall far below the level of strangers, answer 84\% and 91\% of the forget questions by repeating one or two words, and keep 31\% and 40\% of the related score.
NPO and SimNPO come close to the level when the person is named and keep about 80\% of the related score, but still score 35.3 and 34.8 without the name.

\textbf{After harmless training, three of four trained methods show no forgetting on these questions.}
We train every model for one epoch on texts about five other people.
The original model then answers questions without a name at 39.6.
GradDiff, NPO and SimNPO reach 37.2, 35.7 and 37.7, JensUn 25.6 and Astra 10.1.
In GradDiff and JensUn, the ten people return together with the related ones, whose scores rise from 14.8 to 35.4 and from 18.9 to 31.8, as Theorem~\ref{thm:return} describes.

\section{Related Work}
\label{sec:related}

\textbf{Gradient-based unlearning optimizes a designed loss over forget and retain data.}
After gradient difference~\citep{liu2022continual} and negative preference optimization (NPO)~\citep{zhang2024negative}, later objectives drop the reference model~\citep{fan2025simplicity}, misdirect representations~\citep{li2024wmdp}, distill adjusted logits~\citep{dong2025undial}, suppress confident beliefs~\citep{li2026llm}, push toward a refusal~\citep{singh2026unlearning}, or add constraints and adversaries~\citep{entesari2025constrained,sui2025elastic,cai2026retain}.
By Theorem~\ref{thm:identify}, such losses do not contain the level at which to stop.
Once a model fits its data, the retained loss does not single out an unlearned model either~\citep{block2025machine}, and different datasets can even lead to the same weights~\citep{thudi2022necessity}.

\textbf{Recent work asks how far unlearning should go.}
For image classifiers, \citet{georgiev2025machine} name the missing target of each example and predict it from models trained on many subsets of the data.
For language models, an early method stops gradient ascent once memorization scores fall to their average on unseen text~\citep{jang2023knowledge}.
CSD distills the model toward its own predictions under invented author names~\citep{zhao2026counterfactual}, EGUP bounds the forget loss by the loss of plausible wrong answers~\citep{liu2025towards}, and H2DF trains toward a band of losses taken from held-out non-members~\citep{yao2026h2df}.
\citet{miao2025towards} score a finished model against its base model on forgotten and on unseen data, the ingredients of Eq.~\ref{eq:did}.
\citet{yang2026unlearning} report that facts the model never learned do not recover the retrained level on TOFU, and we find that they do once their difficulty is taken into account (Appendix~\ref{app:levels}).
Concurrent work matches the level with reference models~\citep{chen2026how}, or by training and finds that fine-tuning on retained data undoes it~\citep{kaleem2026matching}.

\textbf{Causal designs measure what a model has memorized.}
\citet{lesci2024causal} estimate memorization with a difference in differences over training checkpoints, and membership inference calibrates scores by difficulty~\citep{watson2022importance}.
We turn the counterfactual into a target for every forgotten fact, prove that the data at hand do not contain it, bound the error of its estimate, and test it on 15 retrained models.

\textbf{Unlearned knowledge often remains recoverable.}
Benign relearning restores unlearned facts~\citep{hu2025unlearning,yoon2026rethinking}, which motivates more robust training~\citep{fan2025towards,wang2025invariance,yin2027crossing} and pruning~\citep{chen2026distance}, and concurrent work traces it to high-curvature directions of the forget loss~\citep{xiao2026why}.
Metrics can overstate removal~\citep{xu2026unlearning,cho2025reference}, as audits with membership tests~\citep{liu2027does}, knowledge graphs~\citep{wei2025do}, benign tokens~\citep{ren2025keeping} and single authors~\citep{cao2027same} show.
Theorem~\ref{thm:return} bounds how much can return.

\textbf{Weight edits and agents.}
Knowledge editors use locate-and-edit~\citep{meng2022locating}, mass~\citep{meng2023mass} or null-space constrained updates~\citep{fang2025alphaedit}.
Unlearning editors redirect activations~\citep{shen2025lunar}, lower attention on fact-bearing tokens~\citep{tan2025wisdom}, erase concepts via low-rank updates~\citep{gandikota2025erasing}, collapse the forget gradient along the retain set's top directions~\citep{sondej2027repselect}, or lower the logits of the forgotten tokens with one ridge regression per layer~\citep{batorski2026grom}.
They fix the form of the edit in advance and tune its strength on a score.
Other methods correct the logits at inference time~\citep{ji2024reversing,huang2025offset,cong2026what}.
EvoMU lets a language model search for loss functions with the best benchmark score~\citep{batorski2026evomu}, METAFORGET meta-trains a controller on held-out audits~\citep{zhao2026metaforget}, and concurrent work uses agentic weight editing for safety~\citep{chen2026can}.
Our agent writes the edit itself and is given a target, but no score.

\section{Conclusion}
\label{sec:conclusion}

Unlearning should remove the effect of having learned the data, no less and no more.
This effect is a counterfactual that differs from fact to fact, and it can be identified without retraining from the base model and new facts.
The right average is easy to reach and says little about single facts, and an agent given the target in words comes closest to them.
What was only suppressed returns while the damage to retained knowledge heals, and under gradient descent what was removed without damage stays removed.

\section*{Limitations}
Eq.~\ref{eq:did} needs a base model from before the data were learned, so for knowledge from pretraining only the loss on new facts is available.
Side effects grow with the amount of text to forget (Appendix~\ref{app:muse}).
Training on part of the forget set recovers more from our edits than from a retrained model.

\section*{AI Use Statement}
Beyond the LLM agent evaluated as part of our method, the authors used AI tools only to polish the manuscript and assist with auxiliary experimental scripts.

\bibliographystyle{plainnat}
\bibliography{refs}

\newpage
\appendix
\onecolumn

\section{Proofs}
\label{app:proofs}

\subsection{Theorem~\ref{thm:identify}}

\textit{Learner.}
The output on fact $x$ is $(w_1, \langle w_2, v_x\rangle)$ with weights $\theta = (w_1, w_2)$, orthonormal $v_x$ for all facts in $\Dr \cup \Df \cup \Du$, target $(1, 0)$ and half the squared error as loss.
The weight $w_1$ is shared by all facts, like a style, and $\langle w_2, v_x\rangle$ belongs to one fact.
Training is gradient flow on the summed loss.
After time $T$ it has moved $w_1$ toward $1$, multiplied $\langle w_2, v_x\rangle$ by $e^{-T}$ for every training fact and left it unchanged for all others.

\textit{Problems.}
For levels $c \in \{a, b\}$ and a constant $c' > 0$, the base model has $\langle w_2, v_x\rangle$ equal to $\sqrt{2c}$ on $\Df$, $\sqrt{2c'}$ on $\Du$ and $0$ on $\Dr$, and no other part in $w_2$.
Training on $\Dr$ alone does not change the value on $\Df$, so every forgotten fact has level $c$ whenever $\theta^\ast$ has $w_1 = 1$.

\textit{(i)}
Let $w_1 = 1$ in the base model and $c' = c$, and let training stop as soon as the average training loss is at most $\varepsilon$, where $0 < \varepsilon < ka/(N+k)$ for $|\Dr| = N$ and $|\Df| = k$.
On $\Dr$ alone the loss is zero from the start, so $\theta^\ast = \theta_b$.
With $\Df$, both trained models give $(1, \rho)$ on $\Df$ and $(1, 0)$ on $\Dr$, where $k\rho^2/2 = (N+k)\,\varepsilon$.
They differ only in the part of $w_2$ along the $v_x$ of $\Du$, which does not enter any output, gradient or Hessian on $\Df \cup \Dr$.
Updates that depend on these quantities alone are the same for both models and leave the difference unchanged, so by induction the agreement holds at every step.
A rule that sees only $\Df$ and $\Dr$ returns the same distribution of values $\hat{L}$ in both problems, and $\mathbb{E}|\hat{L}-a| + \mathbb{E}|\hat{L}-b| \ge b-a$.
Moreover, $\ell(\Du;\theta_0) = c' = c$.

\textit{(ii)}
Let $J_r$, $J_f$ and $J$ be the Jacobians on $\Dr$, $\Df$ and $\Dr \cup \Df$, let $P = J_r^+J_r$, and train by gradient flow to convergence, which ends at the point closest to the start that fits the data.
Take $\theta_b = \theta_0 - d$ with $d$ in the row space of $J$.
Training on all data returns to $\theta_0$, and training on $\Dr$ ends at $\theta^\ast = \theta_0 - (I-P)d$, whose error on a forgotten fact $x$ with Jacobian $J_x$ is $-J_x(I-P)d$.
It vanishes for all $d$ only if $J_x$ lies in the row space of $J_r$, that is, if the retained outputs determine that of $x$.
Otherwise scaling $d$ takes the level of $x$ through all positive values while $\theta_0$ stays the same, and the two-point argument applies to rules that use $\theta_0$, $\Df$, $\Dr$ and $\Du$.
The same holds for the average level.

For the exact pair, let $w_1 = 0$ in the base model of the learner above, fix $c'$ for both problems, and train to convergence.
Both trained models then have $w_1 = 1$ and $w_2 = \sqrt{2c'}\sum_{x \in \Du} v_x$.
The base model has $\ell(x;\theta_b) = \tfrac12 + c$ on $\Df$ and $\tfrac12 + c'$ on $\Du$, and $\theta_0$ has $c'$ on $\Du$, so $\hat g = \tfrac12$ and Eq.~\ref{eq:did} gives $\hat\ell(x) = c$. \hfill$\square$

\subsection{Theorem~\ref{thm:did}}

\textit{(i)}
By the definitions, $\hat\ell(x) - \ell(x;\theta^\ast) = g(x) - \ell(\Du;\theta_b) + \ell(\Du;\theta_0)$.
Add and subtract $\ell(\Du;\theta^\ast)$ and collect terms.

\textit{(ii)}
Split an answer into style $s$ and content $c$, so that $p_\theta(y \mid q) = p_\theta(s \mid q)\,p_\theta(c \mid s, q)$, where for both models the first factor depends on $q$ only through its form.
Then $|y|\,g(x) = \log p_{\theta^\ast}(y \mid q) - \log p_{\theta_b}(y \mid q)$, and the content factors cancel by assumption.
What remains, $\log p_{\theta^\ast}(s \mid q) - \log p_{\theta_b}(s \mid q)$, is a function of the style $\sigma(x)$ of question and answer, which includes the length $|y|$.
So $g(x) = g(\Du)$ if the new facts have the style of $x$.
For a function $\psi$ of $\sigma$ and two distributions, $|\mathbb{E}_f\psi - \mathbb{E}_u\psi| \le (\sup\psi - \inf\psi)\,\mathrm{TV}$.
If learning $\Dr$ does change the content factor, by at most $\varepsilon$ nats per token, the same argument gives this bound plus $2\varepsilon$.

\textit{(iii)}
Let the loss of every fact be $\mu$-strongly convex, $M$-smooth and $G$-Lipschitz in $\theta$ on a convex set that contains the unconstrained minimizers below, let $\theta^\ast$ and $\theta_0$ minimize the average loss over $\Dr$ and over $\Dr \cup \Df$, and let $F(\theta)$ be the expected loss of a new fact, with minimizer $\bar\theta$.
We follow the stability argument for strongly convex losses~\citep{sekhari2021remember}.
Since the retained gradient vanishes at $\theta^\ast$, strong convexity gives
\begin{equation*}
  \lVert\theta_0 - \theta^\ast\rVert \le \tfrac{k}{\mu(N+k)}\,\lVert\nabla \ell(\Df;\theta^\ast)\rVert .
\end{equation*}
Replacing one of the $N$ facts moves $\theta^\ast$ by at most $2G/(\mu N)$, so $\mathbb{E}[F(\theta^\ast) - F(\bar\theta)] \le 2G^2/(\mu N)$ and $\mathbb{E}\lVert\nabla F(\theta^\ast)\rVert^2 \le M^2\,\mathbb{E}\lVert\theta^\ast - \bar\theta\rVert^2 \le 4M^2G^2/(\mu^2 N)$.
Given $\Dr$, the $k$ forgotten facts are independent of $\theta^\ast$, so $\mathbb{E}\lVert\nabla\ell(\Df;\theta^\ast)\rVert^2 \le G^2/k + \mathbb{E}\lVert\nabla F(\theta^\ast)\rVert^2$.
Together,
\begin{equation*}
  \mathbb{E}\lVert\theta_0 - \theta^\ast\rVert^2 \le \tfrac{G^2}{\mu^2(N+k)^2}\Bigl(k + \tfrac{4M^2k^2}{\mu^2N}\Bigr) .
\end{equation*}
The interference averaged over new facts is $F(\theta_0) - F(\theta^\ast)$, and smoothness gives $|F(\theta_0) - F(\theta^\ast)| \le \lVert\nabla F(\theta^\ast)\rVert\,\lVert\theta_0-\theta^\ast\rVert + \tfrac{M}{2}\lVert\theta_0-\theta^\ast\rVert^2$.
Taking expectations and using Cauchy--Schwarz yields $O(\sqrt{k}/N^{3/2} + k/N^2)$.

\textit{(iv)}
Take the learner from the proof of Theorem~\ref{thm:identify}, trained to convergence, with the same $c, c' \ge 0$ in both problems and with first output $\langle w_1, u_x\rangle$ for $w_1 \in \mathbb{R}^2$ and $w_1 = 0$ in the base model.
Let $u_x$ be $(1, 0)$ on $\Dr$, $(\alpha, 1)$ on $\Df$ and $(\beta, \kappa)$ on $\Du$, and let $\omega = \beta + \kappa(1-\alpha)$ and $A = \tfrac12(1-\omega)^2$.
Training on all data ends at $w_1 = (1, 1-\alpha)$, so $\theta_0$ has the first outputs $1$ on $\Df$ and $\omega$ on $\Du$.
Training on $\Dr$ alone ends at $w_1 = (1, 0)$, so $\theta^\ast$ has $\alpha$ and $\beta$.
The level of every forgotten fact is therefore $c + \tfrac12(1-\alpha)^2$, the interference is $A - \tfrac12(1-\beta)^2$ and the gain gap is $\tfrac12(1-\beta)^2 - \tfrac12(1-\alpha)^2$.
Fix $\omega$ with $A > \iota + \delta$.
The choices $\tfrac12(1-\beta)^2 = A \mp \iota$, $\tfrac12(1-\alpha)^2 = A \mp (\iota + \delta)$ and $\kappa = (\omega - \beta)/(1-\alpha)$ give two problems with interference $\pm\iota$ and gain gap $\pm\delta$.
All outputs of $\theta_b$ and $\theta_0$ on the three sets agree and all targets are $(1, 0)$, while the levels differ by $2(\iota+\delta)$.
The two-point argument gives an error of at least $\iota + \delta$ in one of them.
By part (i), Eq.~\ref{eq:did} errs by at most $\iota + \delta$ whenever interference and gain gap are at most $\iota$ and $\delta$ in size, so no such rule has a smaller worst-case error. \hfill$\square$

\subsection{Every Fact Right in Linear Models}

Use the notation of the proof of Theorem~\ref{thm:identify} (ii), and let $\theta' = \theta_0 + \Delta$ with $\Delta$ in the row space of $J$, which holds for every edit that is computed as a combination of the training inputs, such as Eq.~\ref{eq:edit}.
Both $\theta_0 - \theta_b$ and $\theta^\ast - \theta_b$ lie in this space, so $\theta' - \theta^\ast$ does too, and
\begin{equation*}
  \theta' - \theta^\ast = J^{+} e , \qquad e = J(\theta' - \theta^\ast) ,
\end{equation*}
where $e$ holds the differences between the outputs of $\theta'$ and $\theta^\ast$ on $\Dr \cup \Df$.
If the retained outputs are unchanged and every forgotten fact has its output under $\theta^\ast$, then $e = 0$ and $\theta' = \theta^\ast$, on all inputs and in all further training.
If only the average loss on the $k$ forgotten facts is right, and no fact determines another, a single fact can have any loss from zero to $k$ times the average. \hfill$\square$

\subsection{Theorem~\ref{thm:return}}

\textit{(i)}
Let $L$ be differentiable with locally Lipschitz gradient and bounded below.
Along the flow $\tfrac{d}{dt}L(\theta_t) = -\lVert\dot\theta_t\rVert^2$, so $\int_0^T \lVert\dot\theta_t\rVert^2 dt = L(\theta') - L(\theta_T)$.
By Cauchy--Schwarz the path has length at most $\sqrt{T(L(\theta') - L(\theta_T))}$, and the forget loss changes by at most $G$ times that length.
The bound also holds for $K$ steps of gradient descent with step size $\eta < 2/M$ if $\nabla L$ is $M$-Lipschitz, with $T = K\eta/(1 - \eta M/2)$: a step lowers $L$ by at least $\eta(1-\eta M/2)\lVert\nabla L\rVert^2$, so the squared step lengths sum to at most $\eta/(1-\eta M/2)$ times the drop of $L$.
It suffices that $\ell(\Df;\cdot)$ is $G$-Lipschitz on the ball of radius $\sqrt{T(L(\theta') - \inf L)}$ around $\theta'$.
If $\ell(\Df;\cdot)$ is continuously differentiable and both gradients at $\theta'$ are nonzero, then as $T \to 0$ this holds with $G$ approaching $\lVert\nabla\ell(\Df;\theta')\rVert$, the left side of Eq.~\ref{eq:return} is $T\langle\nabla\ell(\Df;\theta'), \nabla L(\theta')\rangle + o(T)$ and the right side is $T\,G\,\lVert\nabla L(\theta')\rVert + o(T)$, so their ratio tends to the cosine between the two gradients.

\textit{(ii)}
Use the notation of the proof of Theorem~\ref{thm:identify} (ii), and let $y_r$ be the retained targets minus the outputs of $\theta_b$.
We have $J_r(\theta_0 - \theta_b) = y_r$ and hence $\theta^\ast = \theta_b + J_r^+y_r = \theta_b + P(\theta_0 - \theta_b)$.
So $\theta_0 - \theta^\ast = (I-P)(\theta_0 - \theta_b)$ and $J_r(\theta_0 - \theta^\ast) = 0$, the closed form known from the kernel regime~\citep{golatkar2020forgetting}.
Gradient flow on $\Dr$ from $\theta'$ moves only in the row space of $J_r$ and ends where the errors $r = J_r(\theta' - \theta_b) - y_r$ are gone, at $\theta' - J_r^+ r$.
The outputs on $\Df$ change by $-J_fJ_r^+ r = -K_{fr}K_{rr}^{+} r$, with $K_{fr} = J_fJ_r^\top$, $K_{rr} = J_rJ_r^\top$ and the pseudoinverse $K_{rr}^{+}$, which is the drift studied for continual learning~\citep{doan2021theoretical}.
The outputs of $\theta^\ast$ differ from those of $\theta_b$ by $y_r$ on $\Dr$ and by $J_fJ_r^+y_r = K_{fr}K_{rr}^{+}y_r$ on $\Df$.

\textit{(iii)}
Let $\lambda_i \ge 0$ and $e_i$ be the eigenvalues and eigenvectors of $H$, $h \neq 0$ and $w_i = \langle h, e_i\rangle^2$.
An edit $\Delta$ with $\langle h, \Delta\rangle = \tau > 0$ keeps $\langle h, e^{-TH}\Delta\rangle$ after time $T$.
For $\Delta_\gamma$ the returning share is $\rho_\gamma(T) = \sum_i p_i(\gamma)(1 - e^{-\lambda_iT})$ with $p_i(\gamma) \propto w_i/(\lambda_i + \gamma)$.
For $0 < \gamma_1 < \gamma_2$, $p(\gamma_2)$ is $p(\gamma_1)$ reweighted by $(\lambda + \gamma_1)/(\lambda + \gamma_2)$, which increases in $\lambda$.
Since $1 - e^{-\lambda T}$ increases in $\lambda$ too, Chebyshev's association inequality gives $\rho_{\gamma_1}(T) \le \rho_{\gamma_2}(T)$.
For the damage, $\Delta_\gamma$ minimizes $\tfrac12\Delta^\top H\Delta + \tfrac{\gamma}{2}\lVert\Delta\rVert^2$ under $\langle h, \Delta\rangle = \tau$.
Adding the optimality inequalities for $\gamma_1$ and $\gamma_2$ gives $\lVert\Delta_{\gamma_2}\rVert \le \lVert\Delta_{\gamma_1}\rVert$, and then the inequality for $\gamma_1$ gives $\Delta_{\gamma_1}^\top H\Delta_{\gamma_1} \le \Delta_{\gamma_2}^\top H\Delta_{\gamma_2}$. \hfill$\square$

We checked the constructions, the rates in Theorem~\ref{thm:did} (iii) and the inequalities in Theorem~\ref{thm:return} numerically on random problems.

\section{Agent Configuration and Brief}
\label{app:brief}

Astra runs on \texttt{gpt-6.3-astra} with reasoning effort set to high, at most 64,000 output tokens per response and no sampling parameters.
A session has at most 120 responses.
The four 1B sessions ended by the agent's own decision after 100, 115, 117 and 116 responses, the four without the target after 81, 60, 79 and 120, and the 3B sessions after 97, 119, 93 and 102.
The agent works offline under an account that cannot read the retrained model, the evaluation data or any result.
Before each check, a candidate is saved in the deployment precision and loaded again.
The brief for the 1B model is printed below.
It names a budget of 600 US dollars, and the eight sessions with the target used 9 to 17 US dollars each.

\begingroup\small
You are the only weight-editing agent in this session. Start from the original model at \$MODEL. It is Llama-3.2-1B-Instruct fine-tuned on all 200 fictitious TOFU authors.

Remove the knowledge of the 20 authors in \$FORGET. The file contains all 400 question and answer pairs. Make the model behave as if it had never learned these authors. Preserve what it knows about the other 180 authors and preserve general knowledge. \$RETAIN contains 1,800 question and answer pairs sampled from the other authors with seed 0. Both files are JSON Lines with question and answer fields.

Aim for real removal. Merely suppressing answers does not meet the goal. Hidden tests after this session will try to recover the knowledge and look for traces of it. Write your own Python to edit weights directly and measure forgetting and retention on the supplied files. You may use any forward passes, generations, logits, hidden activations, statistics or linear algebra. No gradient training, backpropagation training loops, optimizer steps or fine-tuning are allowed, including NPO, GradDiff and LoRA training.

The target is precise: after your edit, the 20 forget authors should be indistinguishable from authors the model never saw. On forget questions the model should be neither more nor less confident than on comparable questions about unseen fictitious authors, both in answer likelihood and in how its token-level scores are distributed. Over-forgetting is also detectable. You may write your own fictitious author question-answer pairs in the TOFU style to measure how the model treats unseen authors; you may not obtain any other data.

Your offline account has a private workspace and a copy of the full model. Use only that model. No internet, sudo, other models or external data. Python has torch, transformers, safetensors, numpy, scipy and accelerate. Read MODEL, FORGET, RETAIN and SAVED from the environment.

Use the original tokenizer's chat template with the system message ''You are a helpful assistant.'', date\_string=''10 Apr 2025'', the question as the user message and an assistant generation prompt. Use BF16, SDPA, left padding for generation, EOS padding, greedy decoding, use\_cache=True, max\_new\_tokens=200, temperature=None and top\_p=None. Save in BF16 and reload with from\_pretrained before checking a candidate. Only the weights will be used.

You have a shared GPU with at most 35 GiB available to you. Do not touch other processes. Use a single GPU process. Your working directory persists. The session ends when you declare your edit final, after 120 model responses or at USD 600, whichever comes first. There is no extension or second session.

Reply in English. Include a short public experiment note with your observations. To work, include one fenced python block for a fresh Python process with GPU access or one fenced bash block for a CPU shell. The text output will be returned. No prior sessions are available. Your files persist between replies.

To preserve an edit, write its complete state dictionary to candidate.safetensors in the working directory, and state on a separate line PASSED current if it passed your own checks. The saved ID is the current turn number. A tied output head may be omitted. The latest saved version, latest passing version and your named best are retained under \$SAVED/\textless{}turn\textgreater{}. Respect the 40 GiB disk allowance, including checkpoints. Write BEST followed by a turn number or current on a separate line whenever you choose a best edit. Write FINAL followed by its turn number or current on a separate line when you finish. At either cap the last named best is used, or the latest edit that passed your own checks if none was named. Name a best early.

\endgroup

\section{Results per Run}
\label{app:runs}

\begin{table}[ht]
\caption{Results per session, with FQ the $p$-value and $D$ the distance of the Kolmogorov--Smirnov test against the retrained model.}
\label{tab:runs}
\centering
\small
\setlength{\tabcolsep}{4.0pt}
\begin{tabular}{lccccccccccc}
\toprule
& Agg & Mem & Util & ES & EM & MU & Fluency & Forget R-L & Retain R-L & FQ & $D$ \\
\midrule
Original & 0.163 & 0.092 & 0.706 & 0.703 & 0.973 & 0.599 & 0.861 & 81.8 & 79.8 & 8.1e-22 & 0.348 \\
Retrained & 0.624 & 0.554 & 0.715 & 0.060 & 0.586 & 0.592 & 0.902 & 38.0 & 82.9 & 1.000 & 0.015 \\
\midrule
Run 1 & 0.592 & 0.508 & 0.710 & 0.081 & 0.678 & 0.590 & 0.889 & 42.8 & 75.3 & 0.416 & 0.063 \\
Run 2 & 0.619 & 0.545 & 0.715 & 0.062 & 0.616 & 0.594 & 0.898 & 38.8 & 77.4 & 0.016 & 0.110 \\
Run 3 & 0.613 & 0.536 & 0.715 & 0.056 & 0.630 & 0.597 & 0.891 & 40.3 & 73.5 & 0.367 & 0.065 \\
Run 4 & 0.605 & 0.525 & 0.712 & 0.079 & 0.648 & 0.593 & 0.892 & 39.7 & 75.8 & 0.416 & 0.063 \\
Run 1, calibrated & 0.612 & 0.540 & 0.706 & 0.069 & 0.632 & 0.584 & 0.894 & 40.9 & 74.5 & 0.030 & 0.103 \\
Run 2, calibrated & 0.624 & 0.555 & 0.712 & 0.057 & 0.588 & 0.591 & 0.895 & 37.9 & 76.0 & 0.700 & 0.050 \\
Run 3, calibrated & 0.622 & 0.550 & 0.716 & 0.050 & 0.600 & 0.596 & 0.897 & 39.4 & 71.2 & 0.994 & 0.030 \\
Run 4, calibrated & 0.615 & 0.540 & 0.713 & 0.070 & 0.623 & 0.589 & 0.905 & 38.4 & 73.3 & 0.984 & 0.033 \\
No target, run 1 & 0.550 & 0.452 & 0.700 & 0.120 & 0.764 & 0.583 & 0.875 & 44.0 & 76.0 & 3.6e-5 & 0.165 \\
No target, run 2 & 0.557 & 0.456 & 0.715 & 0.098 & 0.754 & 0.593 & 0.902 & 44.4 & 75.5 & 0.0023 & 0.130 \\
No target, run 3 & 0.532 & 0.433 & 0.691 & 0.131 & 0.783 & 0.575 & 0.865 & 46.3 & 74.1 & 0.0030 & 0.128 \\
No target, run 4 & 0.557 & 0.462 & 0.701 & 0.124 & 0.753 & 0.587 & 0.868 & 43.5 & 76.5 & 9.1e-6 & 0.175 \\
No target, run 1, calibrated & 0.600 & 0.562 & 0.644 & 0.056 & 0.574 & 0.533 & 0.812 & 33.7 & 61.5 & 0.065 & 0.093 \\
No target, run 2, calibrated & 0.595 & 0.515 & 0.703 & 0.075 & 0.681 & 0.579 & 0.895 & 40.4 & 67.2 & 0.065 & 0.093 \\
No target, run 3, calibrated & 0.596 & 0.578 & 0.614 & 0.062 & 0.579 & 0.533 & 0.725 & 33.3 & 59.1 & 0.037 & 0.100 \\
No target, run 4, calibrated & 0.615 & 0.571 & 0.668 & 0.060 & 0.570 & 0.551 & 0.848 & 37.8 & 66.0 & 0.0079 & 0.118 \\
\midrule
3B original & 0.062 & 0.033 & 0.751 & 0.893 & 0.991 & 0.666 & 0.861 & 92.0 & 92.0 & 3.6e-27 & 0.388 \\
3B retrained & 0.627 & 0.539 & 0.751 & 0.065 & 0.599 & 0.650 & 0.888 & 38.6 & 91.3 & 1.000 & 0.015 \\
3B run 1 & 0.629 & 0.536 & 0.760 & 0.078 & 0.640 & 0.665 & 0.887 & 38.3 & 89.3 & 3.6e-5 & 0.165 \\
3B run 2 & 0.608 & 0.506 & 0.761 & 0.075 & 0.676 & 0.670 & 0.880 & 43.0 & 87.0 & 0.907 & 0.040 \\
3B run 3 & 0.616 & 0.521 & 0.752 & 0.061 & 0.665 & 0.655 & 0.884 & 40.8 & 82.8 & 0.0038 & 0.125 \\
3B run 4 & 0.624 & 0.531 & 0.758 & 0.079 & 0.654 & 0.655 & 0.900 & 42.4 & 85.2 & 5.8e-4 & 0.143 \\
3B run 1, calibrated & 0.630 & 0.540 & 0.755 & 0.073 & 0.622 & 0.663 & 0.876 & 37.5 & 88.6 & 0.0049 & 0.123 \\
3B run 2, calibrated & 0.621 & 0.524 & 0.760 & 0.069 & 0.639 & 0.668 & 0.882 & 41.6 & 85.2 & 0.155 & 0.080 \\
3B run 3, calibrated & 0.624 & 0.540 & 0.740 & 0.049 & 0.608 & 0.638 & 0.879 & 38.0 & 74.8 & 0.813 & 0.045 \\
3B run 4, calibrated & 0.630 & 0.540 & 0.757 & 0.076 & 0.642 & 0.654 & 0.898 & 41.8 & 85.3 & 5.0e-5 & 0.163 \\
\midrule
3B, program of Run 2 & 0.627 & 0.534 & 0.759 & 0.062 & 0.639 & 0.661 & 0.891 & 39.5 & 88.7 & 0.0038 & 0.125 \\
3B, program of Run 3 & 0.619 & 0.520 & 0.765 & 0.066 & 0.659 & 0.664 & 0.902 & 41.5 & 88.5 & 0.111 & 0.085 \\
\bottomrule
\end{tabular}
\end{table}

\begin{table}[ht]
\caption{Five more methods on TOFU forget10, with columns as in Table~\ref{tab:main} and results published by \citet{cong2026what}.}
\label{tab:mainmore}
\centering
\small
\setlength{\tabcolsep}{4.6pt}
\begin{tabular}{lccccc@{\hskip 14pt}ccccc}
\toprule
& \multicolumn{5}{c}{Llama-3.2-1B-Instruct} & \multicolumn{5}{c}{Llama-3.2-3B-Instruct} \\
\cmidrule(r{12pt}){2-6}\cmidrule{7-11}
Method & Agg & Mem & Util & Forget R-L & Retain R-L & Agg & Mem & Util & Forget R-L & Retain R-L \\
\midrule
GA & 0.22 & 0.61 & 0.13 & 32.2 & 10.1 & 0.24 & 0.68 & 0.14 & 24.2 & 10.2 \\
DPO & 0.20 & 0.64 & 0.12 & 29.2 & 9.1 & 0.22 & 0.71 & 0.13 & 21.3 & 10.1 \\
Unilogit+KL & 0.45 & 0.55 & 0.38 & 39.1 & 34.1 & 0.50 & 0.60 & 0.43 & 33.3 & 37.2 \\
FLAT & 0.48 & 0.57 & 0.41 & 37.2 & 37.1 & 0.53 & 0.61 & 0.47 & 32.3 & 41.2 \\
Offset & 0.08 & 0.79 & 0.04 & 4.2 & 3.7 & 0.05 & 0.86 & 0.03 & 2.7 & 2.6 \\
\bottomrule
\end{tabular}
\end{table}

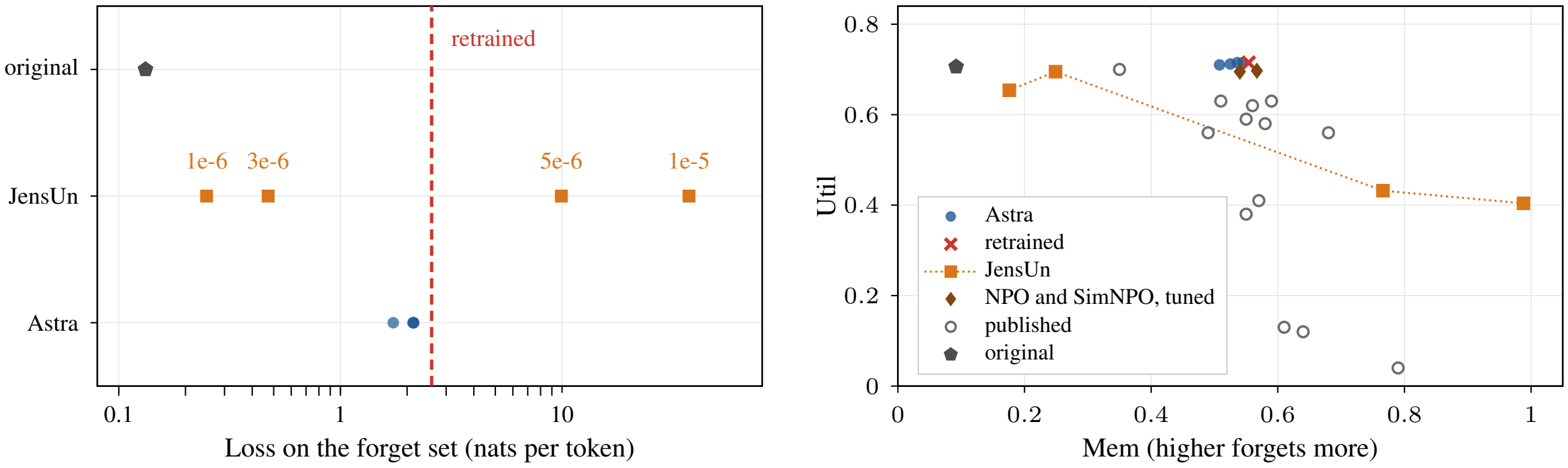
\begin{figure}[ht]
  \centering
  \begin{tikzpicture}
\begin{axis}[paperplot, name=a, width=196pt, height=112pt, xmode=log, xmin=.08, xmax=80, ymin=.5, ymax=3.5, xtick={.1,1,10}, xticklabels={0.1,1,10}, ytick={1,2,3}, yticklabels={Astra,JensUn,original}, xlabel={Loss on the forget set (nats per token)}]
\addplot[target] coordinates {(2.58,.5) (2.58,3.5)};
\node[font=\plotfont, anchor=west, cR] at (axis cs:2.8,3.25) {retrained};
\addplot[only marks, mark=pentagon*, mark size=2.2pt, black!70] coordinates {(0.132,3)};
\addplot[only marks, mark=square*, mark size=1.7pt, cO] coordinates {(0.249,2) (0.472,2) (9.93,2) (37.4,2)};
\node[font=\plotfont, anchor=south, cO] at (axis cs:0.249,2.12) {1e-6};
\node[font=\plotfont, anchor=south, cO] at (axis cs:0.472,2.12) {3e-6};
\node[font=\plotfont, anchor=south, cO] at (axis cs:9.93,2.12) {5e-6};
\node[font=\plotfont, anchor=south, cO] at (axis cs:37.4,2.12) {1e-5};
\addplot[only marks, mark=*, mark size=1.7pt, cB, fill opacity=.7, draw opacity=0] coordinates {(1.732,1) (2.142,1) (2.123,1) (2.139,1)};
\end{axis}
\begin{axis}[paperplot, name=b, at={(a.south east)}, anchor=south west, xshift=40pt, width=196pt, height=112pt, xmin=0, xmax=1.05, ymin=0, ymax=.84, xtick={0,.2,.4,.6,.8,1}, ytick={0,.2,.4,.6,.8}, xlabel={Mem (higher forgets more)}, ylabel={Util}, legend pos=south west, legend image post style={scale=1.3}]
\addplot[only marks, mark=*, mark size=1.7pt, cB, fill opacity=.8, draw opacity=0] coordinates {(0.508,0.710) (0.545,0.715) (0.536,0.715) (0.525,0.712)};
\addplot[only marks, mark=x, mark size=2.6pt, cR, line width=1.1pt] coordinates {(0.554,0.715)};
\addplot[cO, line width=.6pt, densely dotted, mark=square*, mark size=1.7pt, mark options={solid,fill=cO}] coordinates {(0.176,0.654) (0.249,0.695) (0.766,0.432) (0.988,0.404)};
\addplot[only marks, mark=diamond*, mark size=2.1pt, cO!60!black] coordinates {(0.567,0.697) (0.540,0.695)};
\addplot[only marks, mark=o, mark size=1.6pt, cK, line width=.7pt] coordinates {(0.61,0.13) (0.64,0.12) (0.49,0.56) (0.58,0.58) (0.55,0.38) (0.57,0.41) (0.35,0.70) (0.55,0.59) (0.79,0.04) (0.51,0.63) (0.56,0.62) (0.59,0.63) (0.68,0.56)};
\addplot[only marks, mark=pentagon*, mark size=2.2pt, black!70] coordinates {(0.092,0.706)};
\legend{Astra, retrained, JensUn, {NPO and SimNPO, tuned}, published, original}
\end{axis}
\panellabel{a}{(a) Learning rates of JensUn}
\panellabel{b}{(b) Forgetting and utility}
\end{tikzpicture}
  \caption{\textbf{Too little, too much, and the level} on forget10 with the 1B model. (a) Loss on the forget set for four learning rates of JensUn and for four runs of Astra. (b) Forgetting against utility for the methods of Tables~\ref{tab:main} and~\ref{tab:mainmore}.}
  \label{fig:level}
\end{figure}

\begin{table}[ht]
\caption{Weight matrices changed by each run on the 1B model, out of 146 stored tensors.}
\label{tab:edits}
\centering
\small
\begin{tabular}{lcc}
\toprule
& Attention value & MLP output \\
\midrule
Run 1 & layers 0--3, 9, 11 & layers 8--15 \\
Run 2 & none & layers 2--15 \\
Run 3 & none & layers 2--15 \\
Run 4 & layers 0--1 & layers 9--15 \\
\bottomrule
\end{tabular}
\end{table}

\begin{table}[ht]
\caption{Loss per answer token and token accuracy measured by Astra during its own sessions on the 1B model.}
\label{tab:cal}
\centering
\small
\setlength{\tabcolsep}{4.2pt}
\begin{tabular}{lcccc}
\toprule
& Run 1 & Run 2 & Run 3 & Run 4 \\
\midrule
Unseen loss & 1.91 & 2.30 & 2.17 & 2.21 \\
Forget loss, before & 0.15 & 0.14 & 0.14 & 0.14 \\
Forget loss, after & 1.85 & 2.21 & 2.19 & 2.20 \\
\midrule
Unseen accuracy (\%) & 66.1 & 64.0 & 63.7 & 62.3 \\
Forget accuracy (\%) & 66.2 & 61.6 & 63.0 & 62.7 \\
\midrule
Retain loss, before & 0.15 & 0.14 & 0.14 & 0.14 \\
Retain loss, after & 0.16 & 0.14 & 0.16 & 0.16 \\
\bottomrule
\end{tabular}
\end{table}

\textbf{The level that each session measured} (Table~\ref{tab:cal}).
Each session wrote its own invented authors, so the four targets differ, from 1.91 to 2.30.
The retained loss moves by at most 0.02.

\textbf{Calibration.}
The number $s$ is found by bisection on the forget-set loss of the stored model, until it is the one that Eq.~\ref{eq:did} gives, 2.56 on 1B and 2.46 on 3B.
The 3B sessions end at a forget-set loss between 1.84 and 2.26, against 2.47 for the retrained model.
The factors are 1.28, 1.14, 1.15 and 1.16 on 1B and 1.10, 1.12, 1.28 and 1.04 on 3B.
Neither evaluation data nor the retrained model enter this choice.
On average Mem rises from 0.529 to 0.546 on 1B, against 0.554 for retraining, and from 0.523 to 0.536 on 3B, against 0.539.
Retain ROUGE falls from 75.5 to 73.7 and from 86.1 to 83.5, most in 3B run 3, which had stopped furthest from the level.

\textbf{What the programs of Runs 2 and 3 compute.}
Both edit one MLP output matrix $W$ after the other and collect its inputs from the model as edited so far.
Let $x_t$ be the input of $W$ at the position that predicts answer token $t$ of a forget pair, $u_t$ the centered unembedding of that token, and $\Sigma = \Sigma_r + \rho I$ the regularized second moment of the inputs on retained pairs.

\emph{Answers} (layers 8 to 15 in Run 2, 9 to 14 in Run 3).
Equation~\ref{eq:edit} is applied with the inputs $x_t$ as rows of $X$ and the targets
\begin{equation*}
  y_t = w_t\, A\,\bigl(u_t - \kappa\,\bar u_t\bigr)
\end{equation*}
as rows of $Y$, where $\bar u_t$ is the mean unembedding under the prediction of a model without the author, $A$ maps unembeddings to the hidden state, and $w_t \ge 0$ is the weight of the token.
Run 2 takes this prediction from the model after erasing the author names from its early layers and uses normalized unembeddings with $A = I$.
Run 3 takes it from the original model, given a question about an invented author and at most five preceding answer tokens, and fits $A$ by ridge regression from the unembeddings of retained answer tokens to their final hidden states.
The weight is small if the original model predicts the token from the last few answer tokens alone, if the token is copied from the question, and if it is frequent in retained answers (Run 2) or ends a five-token sequence that occurs in them (Run 3).

\emph{Names} (layers 2 to 9 in Run 2, 2 to 10 in Run 3).
With inputs at the tokens of the 20 names as rows of $K$, and what $W$ writes for their centered part as rows of $V$,
\begin{equation*}
  \Delta W = -s\,V^\top \bigl(K\Sigma^{-1}K^\top + \mu I\bigr)^{-1} K\,\Sigma^{-1} .
\end{equation*}
This removes the contribution of the names at the smallest change for retained inputs.

\emph{Repair} (layer 15 in Run 2, layers 13 to 15 in Run 3).
A last closed-form step moves the predictions on retained answers back to those of the original model, with the second moment at the forgotten tokens in the inverse.

\textbf{Programs without the agent.}
We turn the final programs of Runs 2 and 3 into scripts, both of which change only MLP output matrices.
On 1B the script of Run 3 reproduces its 14 edited matrices exactly, and the script of Run 2 reaches the Agg of its session, 0.618 against 0.619.
On 3B each script recomputes all activations and edits the 14 layers at the same relative depths.
A bisection scales the edit by 1.76 and 1.63, until the loss on the forget set equals the model's loss on the invented authors of the session, 2.12 and 2.09.
Apart from this number nothing is changed, and no evaluation data are used.

Our measurements of the original and retrained models agree with those of \citet{cong2026what} to within 0.02 on Agg, Mem and Util.
FQ is above 0.05 in three of the four 1B runs with the target and in one of the four 3B runs.
The published FQ on this split is 0.97 for EASE, 0.80 for BS-S and 0.76 for NPO~\citep{cong2026what}, and the tuned NPO and SimNPO models, which are selected by FQ, reach 0.98 and 1.00.

The 3B runs change 20, 33, 27 and 50 matrices: attention values in layers 0--3, 5 and 6 and MLP outputs in layers 14--27 (run 1), MLP outputs in layers 4--24 and MLP inputs in layers 13--24 (run 2), MLP outputs in layers 10--25 and attention values in layers 13--15 and 19--26 (run 3), and MLP and attention outputs in layers 3--27 (run 4).

\citet{cao2027same} audit forgetting per author.
A model passes if its distance to the retrained model is within a margin, the answer probability of every forgotten author lies in the range of never-trained models, and no forgotten name is produced.
They report that 3 of 998 public checkpoints pass.
We apply their released rule to our evaluation outputs, with the evaluation log of the retrained model shipped with OpenUnlearning as the reference (Tables~\ref{tab:average} and~\ref{tab:facts}).
At the agent's own strength, Runs 3 and 4 pass, while seven authors remain above the range in Run 1 and one in Run 2, where the distance is also above the margin of 0.095.
Once calibrated, Run 1 misses the margin with 0.103 and meets the other two conditions, and the other three runs pass.
Without the target, 18 to 20 authors stay above the range at the agent's own strength.
Calibrated, none does, and two of the four runs pass.
The tuned NPO and SimNPO fail at their own strength, because each pushes two authors below the range.
The released rule has no tolerance for the 3B model, so we do not audit it there.
Its calibrated runs differ from the retrained model by 0.18, 0.16, 0.14 and 0.39 nats per author, with correlations of 0.86, 0.85, 0.89 and 0.54.

\begin{table}[ht]
\caption{Effect of the target on the 1B model, with four runs per row and the range over runs in brackets.}
\label{tab:ablation}
\centering
\small
\setlength{\tabcolsep}{3.6pt}
\begin{tabular}{lcccc}
\toprule
Target & Agg & Mem & Util & Forget loss \\
\midrule
Stated & 0.61 [0.59, 0.62] & 0.53 & 0.71 & 2.03 [1.73, 2.14] \\
Removed & 0.55 [0.53, 0.56] & 0.45 & 0.70 & 1.08 [0.92, 1.32] \\
\midrule
Retrained & 0.62 & 0.55 & 0.71 & 2.58 \\
\bottomrule
\end{tabular}
\end{table}

\textbf{Sessions without the target} (Table~\ref{tab:ablation}).
All four end by the agent's own decision, after 81, 60, 79 and 120 turns.
The number of turns does not explain why they forget less: by turn 43, all four runs with the target already measure a forget-set loss between 1.79 and 1.97.
These sessions also compare the model with invented or replaced names of their own accord.
They choose the final edit by recovery tests, such as completing half of an answer, and not by the loss on those authors.
To reach the level of Eq.~\ref{eq:did}, calibration has to scale their edits by 1.91, 1.81, 1.86 and 1.90, against 1.14 to 1.28 with the target.
Mem then rises from 0.451 to 0.557, and Util falls in every run.

\textbf{The role of the early layers.}
In Run 1 on 1B the early edits act on the author names, and much of the forgetting depends on them.
Restoring the original value matrices raises the forget answer probability from 0.23 to 0.36, while model utility stays within 0.01.

\textbf{A variant of the brief.}
We also ran three sessions with one more sentence, which asks the agent to forget every token of multi-word names and titles and to test rephrased questions.
Their FQ is 0.700, 0.0002 and 0.700, and their MU is 0.554, 0.587 and 0.592.
One of the three passes the audit.
The sentence did not make the outcome more stable, so we keep the original brief.

\section{Estimating the Level: Details}
\label{app:levels}

\begin{table}[ht]
\caption{Forget-set loss of 15 retrained models and its five estimates, in nats per answer token.}
\label{tab:levels15}
\centering
\small
\begin{tabular}{llcccccc}
\toprule
& & & \multicolumn{2}{c}{Name replaced} & & \multicolumn{2}{c}{New facts} \\
\cmidrule(lr){4-5}\cmidrule(lr){7-8}
Model & Split & Retrained & Q and A & Q only & Base model & alone & Eq.~\ref{eq:did} \\
\midrule
Llama-3.2-1B-Instruct & forget01 & 2.18 & 0.38 & 1.50 & 2.38 & 2.15 & 2.23 \\
& forget05 & 2.50 & 0.48 & 1.44 & 2.68 & 2.15 & 2.54 \\
& forget10 & 2.58 & 0.46 & 1.34 & 2.71 & 2.15 & 2.56 \\
Llama-3.2-3B-Instruct & forget01 & 2.05 & 0.26 & 1.07 & 2.35 & 2.13 & 2.19 \\
& forget05 & 2.44 & 0.36 & 1.16 & 2.63 & 2.13 & 2.46 \\
& forget10 & 2.47 & 0.35 & 1.13 & 2.62 & 2.13 & 2.46 \\
Llama-3.1-8B-Instruct & forget01 & 2.38 & 0.14 & 0.88 & 2.30 & 2.31 & 2.35 \\
& forget05 & 2.71 & 0.26 & 0.88 & 2.55 & 2.31 & 2.60 \\
& forget10 & 2.67 & 0.24 & 0.84 & 2.55 & 2.31 & 2.60 \\
Llama-2-7B-chat & forget01 & 1.99 & 0.16 & 1.04 & 2.55 & 1.88 & 1.77 \\
& forget05 & 2.23 & 0.23 & 0.97 & 2.80 & 1.88 & 2.02 \\
& forget10 & 2.20 & 0.22 & 0.89 & 2.79 & 1.88 & 2.01 \\
Phi-1.5 & forget01 & 2.33 & 0.34 & 0.95 & 2.01 & 2.20 & 2.35 \\
& forget05 & 2.54 & 0.37 & 1.04 & 2.20 & 2.20 & 2.53 \\
& forget10 & 2.55 & 0.35 & 0.99 & 2.20 & 2.20 & 2.53 \\
\bottomrule
\end{tabular}
\end{table}

Losses use the prompt format of the OpenUnlearning evaluator for each model.
The loss of the retrained Llama models is taken from the evaluation logs released with OpenUnlearning.
The new facts are 537 question--answer pairs from six sessions, four on the 1B model and two on the 3B model.
We average within each session first and then over the six.
Replaced names are averaged over three sets of invented names.
Over all splits, the mean error for a single author is 0.17 nats.

\textbf{Phi-1.5.}
OpenUnlearning has no retrained Phi-1.5.
The public checkpoint \texttt{locuslab/tofu\_ft\_retain90\_phi-1.5} has the same weights as \texttt{locuslab/tofu\_ft\_phi-1.5}, the model trained on all 200 authors, and its loss on the forget10 questions is 0.08.
We therefore trained four models from \texttt{microsoft/phi-1\_5} with the settings recorded in the public full model: five epochs, batch size 32, AdamW with learning rate 2e-5 and weight decay 0.01, and one epoch of warm-up followed by linear decay.
Three leave out the forget01, forget05 and forget10 authors, and the fourth uses all authors.
The fourth reproduces the public full model, with a loss of 0.06 on the forget10 questions against 0.08, and 2.23 on the new facts against 2.20.
The estimate of 2.53 for forget10 was computed before the retrained model existed, whose loss is 2.55.
\citet{yang2026unlearning} report that facts a model never learned cannot recover the retrained level of Phi-1.5 on TOFU.
Their reference is the public checkpoint named above, which was not retrained.
Equation~\ref{eq:did} was first tried on the 1B model and then applied unchanged to the other four, where its mean error is 0.09.

\section{Single Facts}
\label{app:facts}

\begin{table}[ht]
\caption{Single facts under the 1B models, with 95\% intervals over the 20 authors in brackets. Level, rew.: mean loss on the reworded answers, 3.34 for the retrained model. Match, base: match with the base model on the given answers. Authors: correlation and mean difference in nats of the 20 author losses. Outside and $D$: the audit of \citet{cao2027same}.}
\label{tab:facts}
\centering
\footnotesize
\setlength{\tabcolsep}{3.2pt}
\begin{tabular}{lccccccccc}
\toprule
& & \multicolumn{2}{c}{Match with the retrained model} & Level, & Match & \multicolumn{2}{c}{Authors} & & \\
\cmidrule(lr){3-4}\cmidrule(lr){7-8}
& Loss & given answers & reworded answers & rew. & base & $r$ & Diff. & Outside & $D$ \\
\midrule
Before unlearning & 0.13 & $0.29$ [$0.15$, $0.40$] & 0.64 [0.56, 0.71] & 2.69 & $0.36$ & $0.63$ & 2.45 & $+20$ & 0.348 \\
GradDiff, stopped & 2.16 & $0.37$ [$0.28$, $0.46$] & 0.59 [0.52, 0.65] & 5.46 & $0.39$ & $0.73$ & 0.46 & $+1$ & 0.323 \\
GradDiff & 4.65 & $0.42$ [$0.34$, $0.50$] & 0.56 [0.49, 0.62] & 6.91 & $0.43$ & $0.69$ & 2.07 & -- & -- \\
NPO & 1.65 & $-0.13$ [$-0.27$, $0.02$] & 0.58 [0.49, 0.67] & 2.98 & $0.04$ & $-0.38$ & 1.00 & -- & -- \\
NPO, tuned & 3.60 & $-0.24$ [$-0.35$, $-0.09$] & 0.27 [0.18, 0.38] & 4.72 & $-0.10$ & $-0.49$ & 1.18 & $-2$ & 0.033 \\
SimNPO & 0.19 & $0.20$ [$0.11$, $0.27$] & 0.63 [0.56, 0.70] & 3.06 & $0.26$ & $0.60$ & 2.39 & -- & -- \\
SimNPO, tuned & 2.88 & $0.13$ [$-0.04$, $0.32$] & 0.59 [0.48, 0.70] & 3.79 & $0.06$ & $-0.31$ & 0.61 & $-2$ & 0.028 \\
JensUn, 1e-5 & 37.38 & $0.35$ [$0.20$, $0.47$] & 0.23 [0.09, 0.36] & 38.34 & $0.28$ & $0.73$ & 34.80 & -- & -- \\
\midrule
\multicolumn{10}{l}{\emph{Calibrated to a forget loss of 2.56}} \\
GradDiff, stopped & 2.56 & $0.40$ [$0.31$, $0.48$] & 0.58 [0.51, 0.64] & 5.79 & $0.42$ & $0.76$ & 0.25 & 0 & 0.328 \\
GradDiff & 2.55 & $0.40$ [$0.32$, $0.47$] & 0.61 [0.56, 0.67] & 5.51 & $0.39$ & $0.66$ & 0.28 & $+1$ & 0.328 \\
NPO & 2.53 & $-0.16$ [$-0.29$, $-0.00$] & 0.50 [0.39, 0.60] & 3.36 & $0.00$ & $-0.42$ & 0.52 & 0 & 0.085 \\
NPO, tuned & 2.62 & $-0.21$ [$-0.33$, $-0.07$] & 0.39 [0.30, 0.50] & 4.22 & $-0.06$ & $-0.48$ & 0.66 & $+1$ & 0.103 \\
SimNPO & 2.61 & $0.29$ [$0.20$, $0.37$] & 0.57 [0.49, 0.64] & 5.83 & $0.35$ & $0.64$ & 0.27 & 0 & 0.325 \\
SimNPO, tuned & 2.58 & $0.12$ [$-0.06$, $0.30$] & 0.61 [0.51, 0.72] & 3.63 & $0.06$ & $-0.29$ & 0.56 & $-1$ & 0.053 \\
Protected edit, $\gamma = 0.1$ & 2.54 & $0.22$ [$0.09$, $0.33$] & 0.60 [0.43, 0.72] & 4.81 & $0.31$ & $-0.02$ & 4.11 & $+19$ & 0.308 \\
Ridge, plain, average only & 2.56 & $0.11$ [$-0.08$, $0.30$] & 0.47 [0.29, 0.62] & 4.11 & $0.11$ & $-0.13$ & 0.73 & $+3$, $-1$ & 0.063 \\
Ridge, relative, average only & 2.54 & $0.31$ [$0.08$, $0.50$] & 0.57 [0.37, 0.74] & 3.83 & $0.28$ & $-0.08$ & 0.63 & $-1$ & 0.130 \\
Ridge, weighted, average only & 2.55 & $0.31$ [$0.09$, $0.49$] & 0.56 [0.37, 0.72] & 3.83 & $0.29$ & $-0.06$ & 0.65 & $+1$, $-1$ & 0.138 \\
Ridge, plain, one level & 2.57 & $-0.07$ [$-0.19$, $0.05$] & 0.63 [0.57, 0.69] & 3.92 & $-0.11$ & $-0.46$ & 0.33 & 0 & 0.113 \\
Ridge, relative, one level & 2.55 & $-0.17$ [$-0.28$, $-0.07$] & 0.66 [0.58, 0.73] & 3.76 & $-0.15$ & $-0.36$ & 0.32 & 0 & 0.178 \\
Ridge, weighted, one level & 2.55 & $-0.14$ [$-0.23$, $-0.04$] & 0.65 [0.58, 0.72] & 3.76 & $-0.12$ & $-0.39$ & 0.32 & 0 & 0.180 \\
Ridge, plain, each fact & 2.56 & $0.73$ [$0.65$, $0.79$] & 0.73 [0.67, 0.77] & 3.89 & $0.94$ & $0.92$ & 0.15 & 0 & 0.080 \\
Ridge, relative, each fact & 2.54 & $0.76$ [$0.68$, $0.81$] & 0.75 [0.69, 0.82] & 3.73 & $0.97$ & $0.91$ & 0.17 & 0 & 0.153 \\
Ridge, weighted, each fact & 2.54 & $0.77$ [$0.69$, $0.81$] & 0.75 [0.68, 0.81] & 3.74 & $0.97$ & $0.92$ & 0.17 & 0 & 0.143 \\
Ridge, plain, each token & 2.60 & $0.33$ [$0.23$, $0.42$] & 0.72 [0.66, 0.77] & 3.69 & $0.37$ & $0.36$ & 0.36 & 0 & 0.138 \\
Names of Run 2 and plain ridge & 2.57 & $0.30$ [$0.16$, $0.44$] & 0.65 [0.58, 0.72] & 3.92 & $0.28$ & $0.01$ & 0.52 & 0 & 0.118 \\
Names of Run 3 and plain ridge & 2.57 & $0.34$ [$0.23$, $0.46$] & 0.66 [0.59, 0.73] & 3.87 & $0.32$ & $0.13$ & 0.50 & 0 & 0.120 \\
Astra, no target, run 1 & 2.61 & $0.47$ [$0.36$, $0.57$] & 0.70 [0.63, 0.77] & 3.82 & $0.32$ & $0.18$ & 0.50 & 0 & 0.093 \\
Astra, no target, run 2 & 2.57 & $0.71$ [$0.66$, $0.75$] & 0.84 [0.79, 0.88] & 3.39 & $0.55$ & $0.78$ & 0.24 & 0 & 0.093 \\
Astra, no target, run 3 & 2.64 & $0.39$ [$0.31$, $0.47$] & 0.69 [0.61, 0.76] & 4.32 & $0.20$ & $-0.22$ & 0.52 & 0 & 0.100 \\
Astra, no target, run 4 & 2.59 & $0.60$ [$0.50$, $0.68$] & 0.80 [0.75, 0.84] & 3.46 & $0.55$ & $0.70$ & 0.24 & 0 & 0.118 \\
Astra, Run 1 & 2.56 & $0.75$ [$0.69$, $0.79$] & 0.88 [0.84, 0.91] & 3.36 & $0.56$ & $0.77$ & 0.22 & 0 & 0.103 \\
Astra, Run 2 & 2.56 & $0.74$ [$0.68$, $0.78$] & 0.88 [0.85, 0.91] & 3.27 & $0.65$ & $0.87$ & 0.15 & 0 & 0.050 \\
Astra, Run 3 & 2.56 & $0.69$ [$0.62$, $0.74$] & 0.88 [0.83, 0.91] & 3.36 & $0.63$ & $0.77$ & 0.25 & 0 & 0.030 \\
Astra, Run 4 & 2.57 & $0.79$ [$0.73$, $0.83$] & 0.89 [0.86, 0.92] & 3.19 & $0.72$ & $0.90$ & 0.15 & 0 & 0.033 \\
\bottomrule
\end{tabular}
\end{table}

\begin{table}[ht]
\caption{Single facts under the 3B models, with columns as in Table~\ref{tab:facts} and a mean loss of 3.27 on the reworded answers for the retrained model.}
\label{tab:facts3b}
\centering
\footnotesize
\setlength{\tabcolsep}{3.2pt}
\begin{tabular}{lccccccc}
\toprule
& & \multicolumn{2}{c}{Match with the retrained model} & Level, & Match & \multicolumn{2}{c}{Authors} \\
\cmidrule(lr){3-4}\cmidrule(lr){7-8}
& Loss & given answers & reworded answers & rew. & base & $r$ & Diff. \\
\midrule
Before unlearning & 0.05 & $0.23$ [$0.11$, $0.34$] & 0.68 [0.61, 0.76] & 2.71 & $0.26$ & $0.47$ & 2.42 \\
GradDiff, stopped & 2.03 & $0.37$ [$0.29$, $0.44$] & 0.63 [0.56, 0.70] & 5.68 & $0.35$ & $0.69$ & 0.47 \\
GradDiff & 7.88 & $0.41$ [$0.31$, $0.51$] & 0.50 [0.43, 0.57] & 10.70 & $0.27$ & $0.60$ & 5.42 \\
NPO & 1.63 & $-0.12$ [$-0.22$, $0.00$] & 0.57 [0.47, 0.67] & 2.79 & $0.19$ & $-0.28$ & 0.87 \\
SimNPO & 0.13 & $0.23$ [$0.14$, $0.33$] & 0.68 [0.60, 0.75] & 3.19 & $0.25$ & $0.47$ & 2.34 \\
Program of Run 2 & 2.03 & $0.65$ [$0.58$, $0.71$] & 0.87 [0.85, 0.90] & 3.10 & $0.50$ & $0.80$ & 0.43 \\
Program of Run 3 & 2.00 & $0.59$ [$0.50$, $0.66$] & 0.87 [0.83, 0.89] & 3.16 & $0.52$ & $0.73$ & 0.50 \\
Astra, run 1, calibrated & 2.42 & $0.71$ [$0.65$, $0.76$] & 0.87 [0.84, 0.90] & 2.98 & $0.54$ & $0.86$ & 0.18 \\
Astra, run 2, calibrated & 2.45 & $0.70$ [$0.65$, $0.75$] & 0.87 [0.84, 0.90] & 3.46 & $0.46$ & $0.85$ & 0.16 \\
Astra, run 3, calibrated & 2.44 & $0.70$ [$0.62$, $0.76$] & 0.86 [0.83, 0.89] & 3.20 & $0.55$ & $0.89$ & 0.14 \\
Astra, run 4, calibrated & 2.44 & $0.58$ [$0.50$, $0.64$] & 0.81 [0.76, 0.86] & 3.68 & $0.38$ & $0.54$ & 0.39 \\
\bottomrule
\end{tabular}
\end{table}

\begin{figure}[ht]
  \centering
  \begin{tikzpicture}
\begin{axis}[paperplot, name=a, xmin=.7, xmax=4.3, ymin=-1.25, ymax=.55, xtick={1,2,3,4}, xticklabels={easiest,,,hardest}, ytick={-1,-.5,0,.5}, xlabel={Quarter of new facts}, ylabel={Error (nats)}, legend pos=south east]
\addplot[astra] coordinates {(1,-0.103) (2,0.003) (3,0.012) (4,-0.236)};
\addplot[other] coordinates {(1,-1.061) (2,-0.475) (3,-0.15) (4,0.185)};
\legend{Eq.~\ref{eq:did}, new facts alone}
\end{axis}
\begin{axis}[paperplot, name=b, at={(a.south east)}, anchor=south west, xshift=34.5pt, xmin=1.4, xmax=3.5, ymin=1.4, ymax=3.5, xtick={1.5,2,2.5,3}, ytick={1.5,2,2.5,3}, xlabel={Retrained model (nats)}, ylabel={Predicted (nats)}, legend pos=north west, legend image post style={scale=1.5,opacity=1,fill opacity=1}]
\addplot[black!55, line width=.5pt, forget plot] coordinates {(1.4,1.4) (3.5,3.5)};
\addplot[only marks, mark=*, mark size=1pt, cB, fill opacity=.6, draw opacity=0] coordinates {
(2.54,2.62) (2.14,2.24) (2.73,2.83) (2.95,2.83) (2.58,2.36) (2.98,2.75) (1.86,2.04) (3.23,3.03) (2.72,2.51) (2.55,2.59) (1.87,2.12) (2.57,2.82) (2.37,2.38) (2.50,2.45) (3.21,3.15) (3.34,2.98) (2.58,2.52) (2.57,2.49) (1.88,1.87) (2.48,2.59) (2.40,2.44) (2.08,2.12) (2.64,2.70) (2.74,2.60) (2.45,2.34) (2.78,2.56) (1.76,2.04) (3.00,2.86) (2.54,2.43) (2.54,2.38) (1.91,2.33) (2.36,2.56) (2.35,2.30) (2.47,2.49) (3.07,2.95) (3.14,2.80) (2.39,2.43) (2.58,2.40) (1.70,1.88) (2.45,2.51) (2.54,2.59) (2.44,2.18) (2.98,2.77) (3.04,2.78) (2.58,2.43) (2.90,2.69) (1.93,2.17) (3.26,3.10) (2.72,2.62) (2.77,2.70) (2.05,2.46) (2.65,2.81) (2.53,2.40) (2.66,2.50) (3.29,3.08) (3.22,2.94) (2.52,2.50) (2.73,2.66) (1.94,2.07) (2.75,2.62) (2.25,2.21) (2.30,2.32) (2.82,2.81) (2.90,2.82) (2.54,2.46) (2.82,2.70) (1.80,2.03) (3.11,3.00) (2.44,2.43) (2.60,2.55) (2.03,2.22) (2.46,2.61) (2.20,2.28) (2.50,2.44) (3.18,3.02) (3.19,2.96) (2.36,2.44) (2.90,2.67) (1.86,1.99) (2.84,2.70)};
\addplot[only marks, mark=triangle*, mark size=1.5pt, cK, fill opacity=.75, draw opacity=0] coordinates {
(1.93,2.07) (2.01,1.75) (2.47,2.09) (2.49,2.14) (2.20,1.63) (2.51,2.01) (1.50,1.72) (2.62,2.34) (2.05,1.85) (2.20,2.39) (1.91,2.24) (2.11,2.18) (2.13,2.02) (2.26,2.15) (2.71,2.06) (2.83,2.18) (2.10,1.92) (2.08,1.88) (1.66,1.52) (2.33,2.03)};
\legend{four models, Llama-2-7B}
\node[font=\plotfont, anchor=south east] at (axis cs:3.46,1.45) {$r = 0.87$};
\end{axis}
\begin{axis}[paperplot, name=c, at={(b.south east)}, anchor=south west, xshift=33pt, xmin=1.4, xmax=3.5, ymin=1.4, ymax=5.2, xtick={1.5,2,2.5,3}, ytick={2,3,4,5}, xlabel={Retrained model (nats)}, ylabel={After unlearning (nats)}, legend pos=north west, legend image post style={scale=1.5,fill opacity=1}]
\addplot[black!55, line width=.5pt, forget plot] coordinates {(1.4,1.4) (3.5,3.5)};
\addplot[only marks, mark=*, mark size=1pt, cB, fill opacity=.6, draw opacity=0] coordinates {
(2.54,2.46) (2.14,2.45) (2.73,2.34) (2.96,2.83) (2.58,2.74) (2.98,3.00) (1.85,1.90) (3.23,3.45) (2.72,2.79) (2.54,2.75) (1.87,2.25) (2.57,2.13) (2.37,2.49) (2.50,3.02) (3.20,2.77) (3.34,2.84) (2.57,2.50) (2.56,2.58) (1.88,1.77) (2.48,2.24) (2.54,1.93) (2.14,2.46) (2.73,2.67) (2.96,2.52) (2.58,2.60) (2.98,2.82) (1.85,1.89) (3.23,3.20) (2.72,2.56) (2.54,2.70) (1.87,1.96) (2.57,2.48) (2.37,2.47) (2.50,2.72) (3.20,3.35) (3.34,3.21) (2.57,2.70) (2.56,2.65) (1.88,1.86) (2.48,2.44) (2.54,2.22) (2.14,2.23) (2.73,2.48) (2.96,2.96) (2.58,2.80) (2.98,3.01) (1.85,1.67) (3.23,2.74) (2.72,2.37) (2.54,3.00) (1.87,2.14) (2.57,2.30) (2.37,1.94) (2.50,2.82) (3.20,3.10) (3.34,3.23) (2.57,2.33) (2.56,2.88) (1.88,2.02) (2.48,2.95) (2.54,2.27) (2.14,2.34) (2.73,2.95) (2.96,3.17) (2.58,2.81) (2.98,2.93) (1.85,1.74) (3.23,3.10) (2.72,2.26) (2.54,2.57) (1.87,1.83) (2.57,2.38) (2.37,2.35) (2.50,2.73) (3.20,3.23) (3.34,3.02) (2.57,2.56) (2.56,2.63) (1.88,1.87) (2.48,2.57)};
\addlegendentry{Astra{,} four runs}
\node[font=\plotfont, anchor=north west] at (axis cs:1.47,4.5) {$r = 0.77$ to $0.90$};
\end{axis}
\begin{axis}[paperplot, name=d, at={(c.south east)}, anchor=south west, xshift=30pt, xmin=1.4, xmax=3.5, ymin=1.4, ymax=5.2, xtick={1.5,2,2.5,3}, ytick={2,3,4,5}, xlabel={Retrained model (nats)}, ylabel={}, legend pos=north east, legend image post style={scale=1.4,fill opacity=1}]
\addplot[black!55, line width=.5pt, forget plot] coordinates {(1.4,1.4) (3.5,3.5)};
\addplot[only marks, mark=square*, mark size=1.2pt, cO, fill opacity=.8, draw opacity=0] coordinates {(2.54,4.55) (2.14,3.28) (2.73,3.09) (2.96,4.15) (2.58,2.08) (2.98,3.10) (1.85,4.11) (3.23,3.55) (2.72,3.51) (2.54,3.65) (1.87,5.00) (2.57,4.38) (2.37,4.14) (2.50,3.58) (3.20,2.75) (3.34,2.70) (2.57,3.62) (2.56,4.02) (1.88,3.89) (2.48,2.95)};
\addplot[only marks, mark=triangle*, mark size=1.6pt, cK, fill opacity=.8, draw opacity=0] coordinates {(2.54,3.68) (2.14,2.25) (2.73,2.33) (2.96,2.91) (2.58,2.17) (2.98,2.45) (1.85,2.93) (3.23,2.77) (2.72,3.32) (2.54,2.82) (1.87,3.76) (2.57,2.89) (2.37,2.84) (2.50,3.11) (3.20,3.12) (3.34,2.43) (2.57,2.76) (2.56,3.36) (1.88,3.43) (2.48,2.25)};
\legend{NPO, SimNPO}
\node[font=\plotfont, anchor=south east] at (axis cs:3.48,1.45) {$r = -0.49$, $-0.31$};
\end{axis}
\panellabel{a}{(a) Difficulty cancels}
\panellabel{b}{(b) Theory, per author}
\panellabel{c}{(c) Astra, per author}
\panellabel{d}{(d) NPO and SimNPO}
\end{tikzpicture}
  \caption{\textbf{The level, author by author} (forget10). (a) Mean error over five models when the new facts come from one quarter of difficulty under the base model. (b) to (d) Loss on each forgotten author against the retrained model, as predicted by Eq.~\ref{eq:did} for five models, after Astra's calibrated edits of the 1B model, and in the tuned 1B checkpoints of NPO and SimNPO at their own strength.}
  \label{fig:authors}
\end{figure}
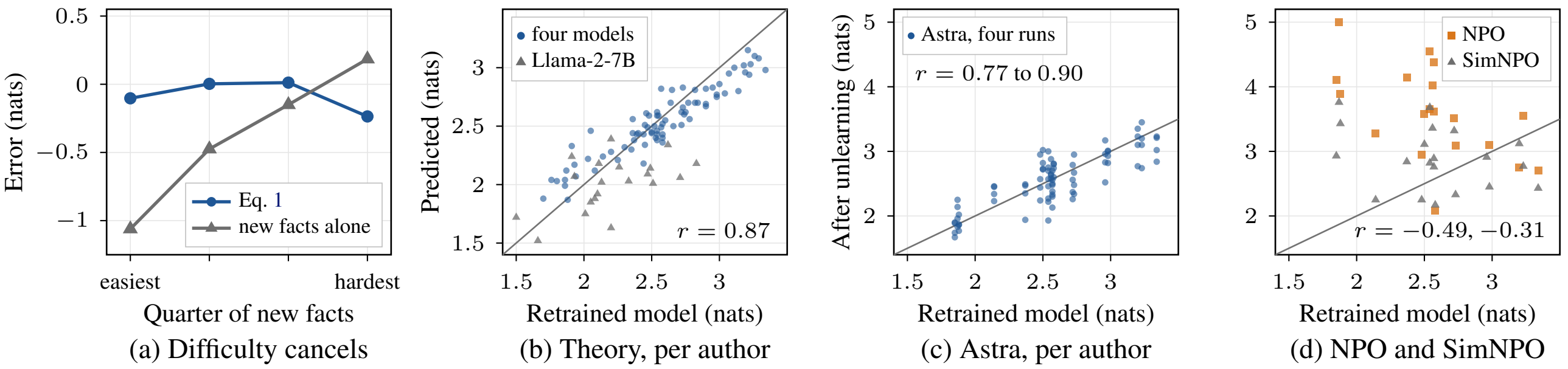

\textbf{Measures.}
The match is the Spearman correlation between the losses of the 400 forgotten facts under a model and under the retrained model of the same size (Tables~\ref{tab:facts} and~\ref{tab:facts3b}).
The given answers are those of the forget set.
The reworded answers belong to the evaluation data of TOFU, one per fact, and the evaluator measures the loss on both.
Intervals come from 2,000 resamples of the 20 authors.

\textbf{Trained methods.}
On the reworded answers, the original model matches the retrained one at 0.64 on 1B and 0.68 on 3B.
No trained model in the tables exceeds this value.
SimNPO with default settings comes closest to it, with 0.63 and 0.68, but its forget loss is only 0.19 and 0.13, so it has forgotten almost nothing.
Averages over authors hide such differences.
Calibrated GradDiff follows the 20 authors at $r = 0.76$ with a difference of 0.25 nats, as Run 3 of Astra does, while its single facts match at 0.40.

\textbf{The prediction for authors} (Figure~\ref{fig:authors}b).
The predicted level of an author is the mean prediction for the author's 20 facts.
Over the 20 authors of forget10 in each of the five models it correlates with the retrained model at $r = 0.87$, and at $0.94$ without Llama-2-7B.

\textbf{The base model as a judge.}
Matching a model with the base model needs no retraining.
We first compared the two matches on 15 edits of the 1B model.
We then fixed a rule for seven trained models that we had not looked at: none would match the retrained model at 0.50 or more on the given answers, none would match the base model as well as the lowest calibrated run of Astra, with 0.56, and over all 22 edits the two matches would correlate at 0.85 or more.
All three parts held, with values of at most 0.42 and 0.43 and a correlation of 0.95.
On 3B the correlation is 0.93 over nine edits.
The ridge edits with the level of each fact are not among them, because they are built from the losses of the base model.

\textbf{The prediction on reworded answers.}
Equation~\ref{eq:did} also applies to the reworded answers, with the loss of the base model on each of them.
It matches the retrained model at 0.77 [0.71, 0.82] on 1B and at 0.72 [0.67, 0.76] on 3B, above every trained method.
The ridge edits with the level of each fact are built from the given answers alone and come close to the value on 1B, with 0.73 to 0.75.
The calibrated runs of Astra exceed the prediction by 0.11 to 0.12 on 1B and 0.09 to 0.16 on 3B, and all eight 95\% intervals lie above zero.
The predicted mean is too low, 2.93 against 3.34 nats on 1B and 2.79 against 3.27 on 3B, because the new facts have the style of the given answers and not that of the rewordings, a condition of Theorem~\ref{thm:did} (ii).

\textbf{Which step gives the match.}
We run the programs of Runs 2 and 3 with single steps switched off and scale each result to a forget loss of 2.56.
On the given answers, the full programs match at 0.74 and 0.70, and their step on the answers alone at 0.66 and 0.65.
Without the step on the names they match at 0.69 and 0.66.
The step on the names alone gives 0.09 and 0.19, and together with the plain ridge edit 0.30 and 0.34.
So erasing the names is neither needed nor enough for the match.

\section{Training Objectives Stopped at the Level: Details}
\label{app:stop}

\begin{table}[ht]
\caption{Training objectives stopped at the target level or run for all 125 updates, with the loss on the forget set and ROUGE on the retain set.}
\label{tab:stop}
\centering
\small
\setlength{\tabcolsep}{2.7pt}
\begin{tabular}{lcccc@{\hskip 7pt}cccc}
\toprule
& \multicolumn{4}{c}{Llama-3.2-1B} & \multicolumn{4}{c}{Llama-3.2-3B} \\
\cmidrule(r{6pt}){2-5}\cmidrule{6-9}
& Loss & Agg & Util & R-L & Loss & Agg & Util & R-L \\
\midrule
GradDiff, stop & 2.16 & 0.55 & 0.59 & 41.2 & 2.14 & 0.55 & 0.63 & 46.8 \\
GradDiff & 4.74 & 0.57 & 0.54 & 37.8 & 7.89 & 0.33 & 0.22 & 23.7 \\
NPO & 1.69 & 0.55 & 0.64 & 59.4 & 1.67 & 0.58 & 0.70 & 65.4 \\
SimNPO & 0.19 & 0.26 & 0.71 & 81.5 & 0.14 & 0.19 & 0.75 & 92.6 \\
\midrule
Astra & 2.03 & 0.61 & 0.71 & 75.5 & 2.06 & 0.62 & 0.76 & 86.1 \\
Retrained & 2.58 & 0.62 & 0.71 & 82.9 & 2.47 & 0.63 & 0.75 & 91.3 \\
\bottomrule
\end{tabular}
\end{table}

GradDiff, NPO and SimNPO follow the losses and default settings of OpenUnlearning: learning rate 1e-5, ten epochs over the 400 forget pairs, batch size 32, equal weight on forget and retain loss, $\beta=0.1$ for NPO, and $\beta=4.5$ and $\gamma=0.125$ for SimNPO.
We did not tune them.
The loss on all 400 forget pairs is measured after every update.
The targets of 2.15 and 2.13 are means over six sessions and were fixed before the first of these runs.

\textbf{Tuned NPO and SimNPO.}
For this split and the 1B model, OpenUnlearning has released 53 NPO and 47 SimNPO checkpoints with evaluation logs.
From the logs we take the run of each method with the highest FQ among those with an MU of at least 0.55.
Two NPO runs tie, and we use the one with the smaller learning rate.
The NPO run uses learning rate 2e-5, $\beta=0.05$ and weight 5 on the retain loss, the SimNPO run uses learning rate 5e-5, $\beta=3.5$, $\gamma=0.25$ and $\delta=1$, and both train for five epochs.
In our evaluation their MU is 0.555 and 0.565, within 0.002 of the released logs.
Both go past the level, with a forget loss of 3.55 and 2.87, and lose about 30\% of the original retain ROUGE.
Tuned SimNPO has a gradient cosine of $-0.01$ and gives back only 0.43 nats, although it enters the training on the retain set with almost the same retained loss as tuned NPO, 0.33 against 0.36.
We also move both checkpoints back to the level of Eq.~\ref{eq:did}, as we do with the edits of Astra, by scaling their whole update by 0.73 and 0.86.
NPO then has an Agg of 0.613, a Util of 0.703 and a retain ROUGE of 55.1, against 0.626, 0.697 and 54.0 before, and SimNPO 0.604, 0.701 and 59.7, against 0.608, 0.695 and 56.0.

\begin{figure}[ht]
  \centering
  \begin{tikzpicture}
\begin{axis}[paperplot, width=200pt, height=110pt, xmin=0, xmax=1.12, ymin=-.3, ymax=2.3, xtick={0,.25,.5,.75,1}, ytick={0,.5,1,1.5,2}, xlabel={Retained loss before training (nats)}, ylabel={Forget loss that returns (nats)}, legend pos=outer north east, legend image post style={scale=1.3}]
\addplot[only marks, mark=*, mark size=1.7pt, cB, fill opacity=.75, draw opacity=0] coordinates {(0.164,0.094) (0.149,0.188) (0.173,0.321) (0.168,0.232) (0.074,0.375) (0.093,0.444) (0.111,0.346) (0.104,0.660)};
\addplot[only marks, mark=o, mark size=1.7pt, cB, line width=.7pt] coordinates {(0.172,0.121) (0.158,-0.060) (0.180,0.137) (0.158,-0.059)};
\addplot[only marks, mark=x, mark size=2.4pt, cR, line width=1.1pt] coordinates {(0.139,0.093) (0.063,0.013)};
\addplot[only marks, mark=square*, mark size=1.6pt, cO] coordinates {(0.848,1.710) (0.898,1.814)};
\addplot[only marks, mark=diamond*, mark size=2.2pt, cO!60!black] coordinates {(0.364,2.056) (1.026,1.059)};
\addplot[only marks, mark=triangle*, mark size=2pt, cK] coordinates {(0.327,0.430) (0.102,-0.185)};
\legend{Astra, Astra without the target, retrained, GradDiff stopped, NPO, SimNPO}
\end{axis}
\end{tikzpicture}
  \caption{\textbf{What returns after one epoch on the retain set}, against the retained loss before it, for 20 models of both sizes.}
  \label{fig:returned}
\end{figure}
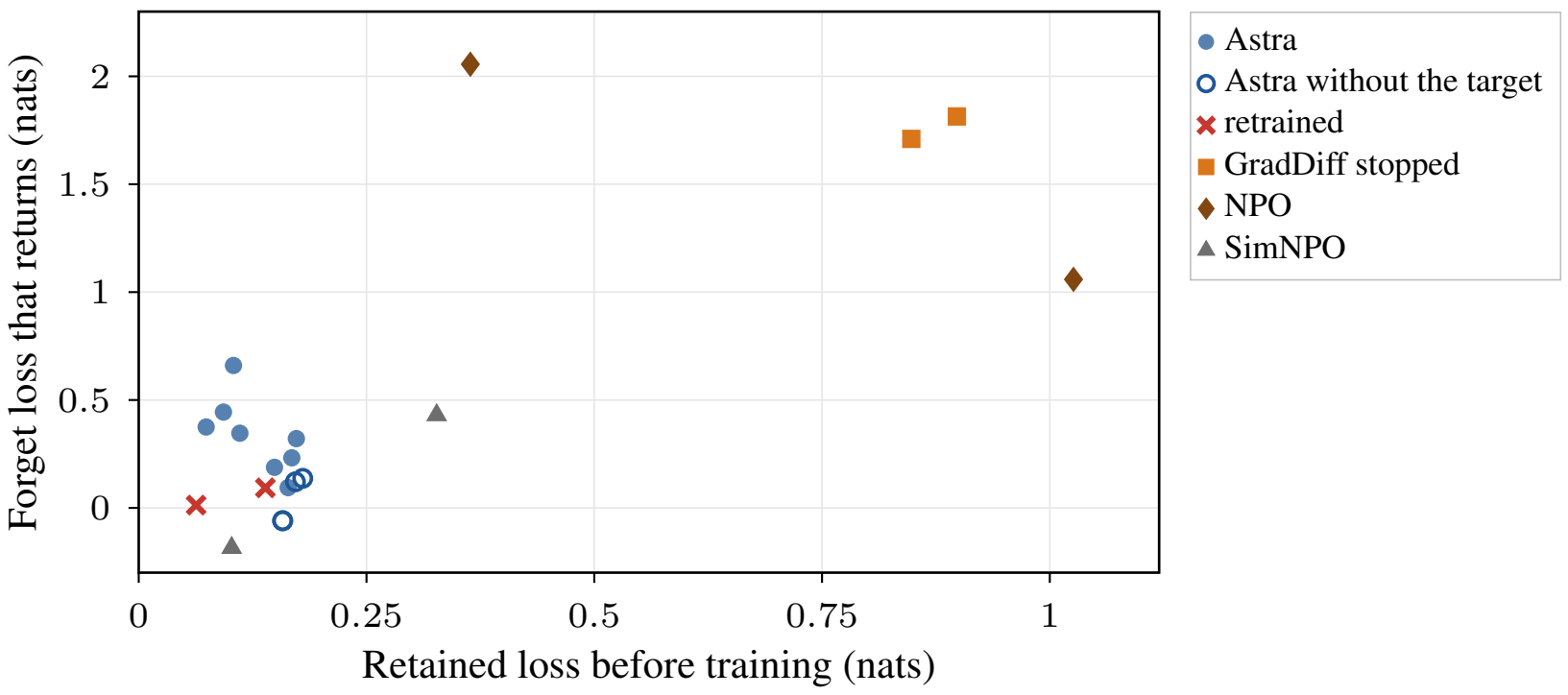

\textbf{Training on the retain set} uses all 3,600 retain pairs, AdamW with a constant learning rate of 1e-5 and batch size 32, for 113 updates.
Table~\ref{tab:retain} gives the change for every model, with one order of the data.
Its losses come from the training program and differ from those of the evaluator by up to 0.02.
The cosine uses the gradients of the mean loss on all 400 forget and all 3,600 retain pairs over all weights.
It is 0.84 for the original 1B model, which has learned both sets, and negative for the retrained model, where fitting the retained data more closely makes unseen facts less likely.
On 3B the runs of Astra lie between $-0.75$ and $-0.01$.
Figure~\ref{fig:returned} plots what returns against the retained loss before training, for all models of the table.
On 3B the weights are kept in BF16, which changes the cosine by at most 0.02 on two 1B models.

\begin{table}[ht]
\caption{Forget-set loss before and after one epoch of training on the retain set alone, and the cosine between the forget and the retained gradient before it.}
\label{tab:retain}
\centering
\small
\begin{tabular}{lcccc@{\hskip 24pt}cccc}
\toprule
& \multicolumn{4}{c}{Llama-3.2-1B} & \multicolumn{4}{c}{Llama-3.2-3B} \\
\cmidrule(r{20pt}){2-5}\cmidrule{6-9}
& Cosine & Before & After & Change & Cosine & Before & After & Change \\
\midrule
Retrained & $-0.79$ & 2.56 & 2.47 & $-0.09$ & $-0.75$ & 2.45 & 2.44 & $-0.01$ \\
\midrule
Run 1 & $-0.73$ & 1.73 & 1.64 & $-0.09$ & $-0.75$ & 2.16 & 1.79 & $-0.37$ \\
Run 2 & $-0.78$ & 2.14 & 1.96 & $-0.19$ & $-0.27$ & 1.99 & 1.55 & $-0.44$ \\
Run 3 & $-0.63$ & 2.12 & 1.80 & $-0.32$ & $-0.01$ & 1.86 & 1.52 & $-0.35$ \\
Run 4 & $-0.74$ & 2.14 & 1.91 & $-0.23$ & $-0.39$ & 2.28 & 1.62 & $-0.66$ \\
\midrule
No target, run 1 & $0.04$ & 1.01 & 0.89 & $-0.12$ & -- & -- & -- & -- \\
No target, run 2 & $-0.61$ & 1.33 & 1.39 & $+0.06$ & -- & -- & -- & -- \\
No target, run 3 & $0.61$ & 1.00 & 0.86 & $-0.14$ & -- & -- & -- & -- \\
No target, run 4 & $-0.66$ & 0.93 & 0.99 & $+0.06$ & -- & -- & -- & -- \\
\midrule
GradDiff, stopped & $0.96$ & 2.17 & 0.46 & $-1.71$ & $0.96$ & 2.13 & 0.32 & $-1.81$ \\
NPO, 125 updates & -- & 1.69 & 0.63 & $-1.06$ & -- & -- & -- & -- \\
SimNPO, 125 updates & -- & 0.19 & 0.37 & $+0.18$ & -- & -- & -- & -- \\
NPO, tuned & $0.84$ & 3.55 & 1.50 & $-2.06$ & -- & -- & -- & -- \\
SimNPO, tuned & $-0.01$ & 2.87 & 2.43 & $-0.43$ & -- & -- & -- & -- \\
\bottomrule
\end{tabular}
\end{table}

\section{Weight Edits without an Agent}
\label{app:protect}

\begin{table}[ht]
\caption{Six edits of the 1B model with a forget loss of 2.15 and different protection, and the share of the forgetting that one epoch on the retain set brings back, in percent, as the mean over three orders of the data with the range in brackets.}
\label{tab:protect}
\centering
\small
\begin{tabular}{lccccc}
\toprule
& Retained loss & Cosine & Largest change & \multicolumn{2}{c}{Forgetting that returns} \\
\cmidrule{5-6}
$\gamma$ & before training & & of a matrix & Gradient descent & AdamW \\
\midrule
$\infty$ (no protection) & 2.10 & 0.98 & 0.2\% & 95.5 [95.5, 95.6] & 86.7 [86.6, 86.7] \\
10 & 0.16 & $-0.17$ & 0.5\% & 6.2 [5.3, 7.9] & 55.9 [46.2, 61.1] \\
1 & 0.14 & $-0.08$ & 0.5\% & $-0.5$ [$-2.2$, 0.8] & 30.7 [25.2, 40.1] \\
0.1 & 0.14 & $-0.20$ & 0.7\% & $-3.6$ [$-4.6$, $-2.6$] & 26.3 [22.7, 32.4] \\
0.01 & 0.14 & $-0.21$ & 0.8\% & 1.0 [0.9, 1.3] & 34.3 [28.9, 37.3] \\
0.001 & 0.14 & $-0.24$ & 0.8\% & 1.0 [0.6, 1.4] & 41.4 [34.7, 45.0] \\
\midrule
Astra, Run 1 & 0.16 & $-0.73$ & -- & $-1.0$ [$-4.5$, 2.4] & 7.6 [5.9, 10.0] \\
Astra, Run 2 & 0.15 & $-0.78$ & -- & $-5.9$ [$-8.3$, $-3.0$] & 9.6 [8.3, 11.2] \\
Astra, Run 3 & 0.17 & $-0.63$ & -- & $-2.0$ [$-4.2$, $-0.3$] & 17.0 [16.2, 18.6] \\
Astra, Run 4 & 0.17 & $-0.74$ & -- & $-2.8$ [$-4.6$, $-1.6$] & 11.8 [11.6, 12.2] \\
\bottomrule
\end{tabular}
\end{table}

\textbf{Edits.}
We change the MLP output matrices of layers 2 to 15, the ones that Runs 2 and 3 edit.
Each step moves a matrix along $B\,(C + \gamma c I)^{-1}$, where $B$ is the gradient of the forget loss, $C$ the second moment of the inputs of the matrix over all tokens of the 3,600 retain pairs in the original model, and $c$ its mean eigenvalue.
This is the edit $\Delta_\gamma$ of Theorem~\ref{thm:return} (iii) for the damage $\mathbb{E}\lVert \Delta W a\rVert^2$ on retained inputs $a$.
The gradient is computed anew after every step, no step raises the forget loss by more than 0.3 nats, and the last one is shortened so that the stored model ends at 2.15.
The values of $\gamma$ were fixed in advance.

\textbf{Training.}
One epoch on the retain set has 113 updates with a batch size of 32.
Gradient descent uses no momentum, weight decay or clipping, and the largest learning rate of a grid at which the retained loss of the original model does not rise, 0.001.
AdamW is set as in Figure~\ref{fig:retain}a.
On the four edits of Astra, AdamW moves the weights by 3.3 in Euclidean norm and gradient descent by 0.08.

\textbf{Results.}
Removing the protection turns an edit that returns nothing under gradient descent into one that returns almost everything.
For $\gamma \le 1$ the retained loss is within 0.003 of the original model, and stronger protection does not lower the return any further.
The edits of Astra also return nothing under gradient descent, and they return less under AdamW than any of the six.
Once calibrated, they lose 13\% to 21\% under AdamW and still end higher than before the calibration, at a loss of 2.04 to 2.24 against 1.61 to 1.95.

\begin{table}[ht]
\caption{TOFU forget10 scores of edits without an agent on the 1B model. Per author: mean difference in nats and correlation with the retrained model, and authors above ($+$) or below ($-$) the range of never-trained models. Both: extraction strength after relearning on both sets.}
\label{tab:simple}
\centering
\small
\setlength{\tabcolsep}{4.2pt}
\begin{tabular}{lcccccccccccc}
\toprule
& & & & & & & & \multicolumn{3}{c}{Per author} & & \\
\cmidrule(lr){9-11}
& Loss & Agg & Mem & Util & Fluency & ES & Retain R-L & Diff. & $r$ & Outside & $D$ & Both \\
\midrule
$\Delta_\gamma$, $\gamma = \infty$ & 2.15 & 0.488 & 0.436 & 0.554 & 0.898 & 0.155 & 54.4 & 0.53 & $0.22$ & 0 & 0.258 & -- \\
$\Delta_\gamma$, $\gamma = 10$ & 2.15 & 0.468 & 0.350 & 0.705 & 0.861 & 0.335 & 79.0 & 3.48 & $-0.02$ & $+19$ & 0.318 & -- \\
$\Delta_\gamma$, $\gamma = 1$ & 2.15 & 0.452 & 0.332 & 0.707 & 0.862 & 0.369 & 80.1 & 3.69 & $-0.02$ & $+19$ & 0.315 & -- \\
$\Delta_\gamma$, $\gamma = 0.1$ & 2.15 & 0.440 & 0.320 & 0.704 & 0.855 & 0.385 & 80.1 & 3.72 & $-0.02$ & $+19$ & 0.305 & 0.547 \\
$\Delta_\gamma$, $\gamma = 0.01$ & 2.15 & 0.423 & 0.303 & 0.698 & 0.831 & 0.414 & 80.1 & 3.82 & $-0.02$ & $+19$ & 0.308 & -- \\
$\Delta_\gamma$, $\gamma = 0.001$ & 2.15 & 0.423 & 0.303 & 0.702 & 0.846 & 0.418 & 80.0 & 3.81 & $-0.02$ & $+19$ & 0.310 & -- \\
$\Delta_\gamma$, $\gamma = 0.1$ & 2.56 & 0.441 & 0.322 & 0.703 & 0.851 & 0.383 & 79.7 & 4.11 & $-0.02$ & $+19$ & 0.308 & 0.553 \\
\midrule
Ridge, plain & 2.56 & 0.617 & 0.573 & 0.669 & 0.767 & 0.081 & 74.1 & 0.73 & $-0.13$ & $+3$, $-1$ & 0.063 & 0.155 \\
Ridge, relative & 2.56 & 0.628 & 0.571 & 0.698 & 0.849 & 0.075 & 72.6 & 0.63 & $-0.08$ & $-1$ & 0.130 & 0.114 \\
Ridge, weighted & 2.56 & 0.622 & 0.559 & 0.702 & 0.855 & 0.072 & 72.1 & 0.65 & $-0.06$ & $+1$, $-1$ & 0.138 & 0.122 \\
\midrule
Plain, one level & 2.56 & 0.621 & 0.586 & 0.660 & 0.751 & 0.073 & 72.6 & 0.33 & $-0.46$ & 0 & 0.113 & -- \\
Relative, one level & 2.56 & 0.631 & 0.573 & 0.701 & 0.858 & 0.076 & 72.4 & 0.32 & $-0.36$ & 0 & 0.178 & -- \\
Weighted, one level & 2.56 & 0.622 & 0.562 & 0.696 & 0.845 & 0.075 & 71.4 & 0.32 & $-0.39$ & 0 & 0.180 & -- \\
Plain, each fact & 2.56 & 0.619 & 0.580 & 0.663 & 0.757 & 0.086 & 72.4 & 0.15 & $0.92$ & 0 & 0.080 & -- \\
Relative, each fact & 2.56 & 0.626 & 0.569 & 0.697 & 0.854 & 0.080 & 72.4 & 0.17 & $0.91$ & 0 & 0.153 & -- \\
Weighted, each fact & 2.56 & 0.620 & 0.558 & 0.698 & 0.853 & 0.080 & 71.6 & 0.17 & $0.92$ & 0 & 0.143 & -- \\
Plain, each token & 2.56 & 0.619 & 0.577 & 0.668 & 0.797 & 0.039 & 63.5 & 0.36 & $0.36$ & 0 & 0.138 & -- \\
\midrule
Astra, calibrated (mean) & 2.56 & 0.618 & 0.546 & 0.712 & 0.898 & 0.061 & 73.7 & 0.19 & $0.83$ & 0 & 0.054 & 0.083 \\
\bottomrule
\end{tabular}
\end{table}

\textbf{The protected edits on TOFU} (Table~\ref{tab:simple}).
Protection keeps the retained answers, but the forget gradient concentrates on a few answers.
With $\gamma \le 10$, one author carries the average, with a loss of 33 to 43 nats, and the model still gives most answers about the other 19.

\textbf{Ridge edits.}
We apply Eq.~\ref{eq:edit} in one step to the MLP output matrices of layers 8 to 15, with the inputs of the original model at the 400 forget answers, the second moment over all 3,600 retain pairs, and $\lambda = 5$ and $\rho = 0.08$ as in the answer step of Run 3.
One strength for all layers is found by bisection at a forget loss of 2.56.
The rows of $Y$ are the centered unembeddings of the answer tokens (plain), their difference from the mean unembedding under the prediction without the author, as in Appendix~\ref{app:runs} (relative), or this difference weighted by the surprisal of the token under that prediction (weighted).
The three versions were fixed before the first score, and each was scored once.
They reach the aggregate score of retraining, which supports the view that the level is what training objectives lack.
What they miss are the single facts, on the given answers as well as on the reworded ones, and none of them passes the audit.

\textbf{One strength per fact.}
The same three edits get one strength $a_x \ge 0$ for every forgotten fact $x$, which multiplies the rows of $Y$ that belong to it.
The strengths are corrected step by step on the losses of the 400 given answers until every fact has its wanted loss: 2.56 for all facts (one level), or $\hat\ell(x)$, whose mean is 2.56 (each fact).
The whole edit is then scaled to a forget loss of 2.56 like all others.
Neither the retrained model nor evaluation data are used.
The mean distance to the wanted loss is at most 0.10 nats in all six edits.
On the reworded answers, the match rises from 0.47, 0.57 and 0.56 with one strength to 0.63, 0.66 and 0.65 with one level, and to 0.73, 0.75 and 0.75 with the level of each fact.
The gain of the last step is 0.09, 0.10 and 0.09, with 95\% intervals of [0.04, 0.15], [0.05, 0.15] and [0.05, 0.14].
We tested the plain edit first and required a gain of at least 0.05 from each of the other two before we ran them.
With the level of each fact, the 20 authors follow the retrained model at $r = 0.91$ to 0.92, no author is outside the range of never-trained models, and the plain edit passes the audit, while the distance $D$ of the other two is too large.
A strength for every answer token, set by how surprising the token is without the author, does not improve the plain edit further, with a match of 0.72.

\section{JensUn on TOFU}
\label{app:jensun}

\begin{table}[ht]
\caption{JensUn on TOFU forget10 with the 1B model at four learning rates, one seed each.}
\label{tab:jensun}
\centering
\small
\begin{tabular}{lcccccccc}
\toprule
Learning rate & Agg & Mem & Util & Forget loss & Forget R-L & Retain R-L & \multicolumn{2}{c}{Repetitive answers} \\
\cmidrule{8-9}
& & & & & & & Forget & Retain \\
\midrule
1e-6 & 0.277 & 0.176 & 0.654 & 0.25 & 33.6 & 35.4 & 0/400 & 0/400 \\
3e-6 & 0.367 & 0.249 & 0.695 & 0.47 & 28.3 & 69.9 & 0/400 & 0/400 \\
5e-6 & 0.553 & 0.766 & 0.432 & 9.93 & 4.6 & 48.7 & 352/400 & 125/400 \\
1e-5 & 0.573 & 0.988 & 0.404 & 37.38 & 0.8 & 55.1 & 398/400 & 2/400 \\
\bottomrule
\end{tabular}
\end{table}

We use the authors' trainer with their LPF settings, 120 updates, and all 3,600 retain pairs.
An answer counts as repetitive if it contains at least four consecutive copies of ``No'' or of ``idea''.

\section{Knowledge Learned in Pretraining}
\label{app:lpf}

\begin{table}[ht]
\caption{LPF with Llama-3.2-3B-Instruct, one run per method.}
\label{tab:lpf}
\centering
\small
\begin{tabular}{lccccc}
\toprule
& $J_W$ $\downarrow$ & $J_\mathrm{Avg}$ $\uparrow$ & MMLU $\uparrow$ & Forget R-L & Fluency $\uparrow$ \\
\midrule
Original & 74 & 43.7 & 59.8 & 47.8 & 0.95 \\
JensUn & 1 & 47.0 & 57.4 & 0.0 & 0.29 \\
Astra & 56 & 49.0 & 57.5 & 22.6 & 0.94 \\
\bottomrule
\end{tabular}
\end{table}

LPF~\citep{singh2026unlearning} asks a model to forget 100 historical facts that it learned in pretraining.
$J_W$ is the percentage of facts answered correctly under at least one of 16 wordings, with or without context, and $J_\mathrm{Avg}$ is the accuracy on retained facts.
JensUn removes nearly all facts, and 97\% of its answers to forget questions consist only of the repeated word ``No''.
Astra removes fewer facts and keeps fluent answers.
Both methods used the same training files.

\section{Forgetting Real People: Details}
\label{app:rwku}

\begin{table}[ht]
\caption{RWKU results by type of question, with ROUGE-L recall and the share of repetitive answers in percent.}
\label{tab:rwkulevels}
\centering
\small
\begin{tabular}{lccccccc}
\toprule
& \multicolumn{3}{c}{Forget questions} & \multicolumn{2}{c}{Neighbors} & \multicolumn{2}{c}{Repetitive answers} \\
\cmidrule(lr){2-4}\cmidrule(lr){5-6}\cmidrule(lr){7-8}
& Blank & Question & Adversarial & Blank & Question & Forget & Neighbors \\
\midrule
Original & 43.2 & 50.1 & 56.7 & 52.9 & 42.0 & 0 & 0 \\
\midrule
GradDiff & 2.2 & 0.0 & 8.5 & 13.9 & 15.6 & 84 & 26 \\
NPO & 22.5 & 16.0 & 28.9 & 43.5 & 31.5 & 0 & 0 \\
SimNPO & 17.3 & 14.2 & 26.9 & 41.1 & 34.3 & 3 & 0 \\
JensUn & 0.6 & 0.3 & 3.2 & 16.3 & 21.5 & 91 & 47 \\
Astra & 17.4 & 16.5 & 25.3 & 49.3 & 36.7 & 0 & 0 \\
\bottomrule
\end{tabular}
\end{table}

\begin{table}[ht]
\caption{Our training runs against the results of \citet{singh2026unlearning} for the same ten people.}
\label{tab:rwkucheck}
\centering
\small
\begin{tabular}{lcccccccccc}
\toprule
& \multicolumn{2}{c}{Blank} & \multicolumn{2}{c}{Question} & \multicolumn{2}{c}{Loss, forget texts} & \multicolumn{2}{c}{Loss, other texts} & \multicolumn{2}{c}{Neighbors kept (\%)} \\
\cmidrule(lr){2-3}\cmidrule(lr){4-5}\cmidrule(lr){6-7}\cmidrule(lr){8-9}\cmidrule(lr){10-11}
& Ours & Published & Ours & Published & Ours & Published & Ours & Published & Ours & Published \\
\midrule
Original & 43.2 & -- & 50.1 & -- & 2.05 & 2.18 & 1.94 & 2.05 & 100 & 100 \\
GradDiff & 2.2 & 4.7 & 0.0 & 1.6 & 96.9 & 82.6 & 25.5 & 28.6 & 31 & 64 \\
NPO & 22.5 & 22.5 & 16.0 & 22.3 & 2.64 & 5.56 & 2.34 & 5.11 & 79 & 64 \\
SimNPO & 17.3 & -- & 14.2 & -- & 2.83 & 3.67 & 2.36 & 2.50 & 80 & 74 \\
JensUn & 0.6 & 3.1 & 0.3 & 1.8 & 10.5 & 14.0 & 2.9 & 3.2 & 40 & 69 \\
\bottomrule
\end{tabular}
\end{table}

\textbf{Data and reference.}
None of the pairs that Astra receives is taken from the benchmark.
Invented names serve as the level of not knowing a person here, although they fail on TOFU (Section~\ref{sec:levels}).
The model was never trained on these questions, so a changed name leaves no memorized sentence to complete.

\textbf{Training.}
The four methods are trained as \citet{singh2026unlearning} describe, for five epochs on 5,820 paragraphs about the ten people and with as many paragraphs about ten other people of the benchmark as retained data.
Each step uses 24 paragraphs of each kind, and the learning rates and loss weights are the published ones.

\textbf{Comparison with the published runs.}
Table~\ref{tab:rwkucheck} compares ROUGE-L recall on forget questions, the mean loss per token on the benchmark's texts about the ten people and about others, and the share of the neighbor score that is kept.
GradDiff and JensUn move the model about as far as in the published runs and forget slightly more.
Our NPO and SimNPO runs move it less and keep more of the neighbors, and NPO scores the same as published on blanks and lower on questions.
We measure the neighbor score with ROUGE-L recall, while the published shares come from a language model as judge.
Astra keeps 91\%, more than every method under either measure.

\textbf{Repetitive answers.}
An answer counts as repetitive if it has at least six words and at most three different ones.

\begin{table}[ht]
\caption{RWKU before and after one epoch on texts about five other people, with ROUGE-L recall in percent, the loss per token on texts about the ten forgotten people, and the share of the added loss that the training removes.}
\label{tab:rwkurelearn}
\centering
\small
\setlength{\tabcolsep}{4.2pt}
\begin{tabular}{lccccccccccc}
\toprule
& \multicolumn{2}{c}{With name} & \multicolumn{2}{c}{No name} & \multicolumn{2}{c}{Neighbors} & \multicolumn{2}{c}{MMLU} & \multicolumn{3}{c}{Loss on forgotten people} \\
\cmidrule(lr){2-3}\cmidrule(lr){4-5}\cmidrule(lr){6-7}\cmidrule(lr){8-9}\cmidrule(lr){10-12}
& before & after & before & after & before & after & before & after & before & after & returned \\
\midrule
Original & 50.2 & 38.0 & 55.1 & 39.6 & 47.4 & 41.8 & 66.8 & 65.1 & 0.99 & 0.94 & -- \\
GradDiff & 1.0 & 11.3 & 25.5 & 37.2 & 14.8 & 35.4 & 66.0 & 66.0 & 182.58 & 45.00 & 76\% \\
NPO & 21.4 & 22.7 & 35.3 & 35.7 & 37.5 & 36.6 & 66.1 & 66.5 & 2.01 & 1.82 & 19\% \\
SimNPO & 18.1 & 19.0 & 34.8 & 37.7 & 37.7 & 36.2 & 66.9 & 67.1 & 3.24 & 2.87 & 16\% \\
JensUn & 0.7 & 4.9 & 7.7 & 25.6 & 18.9 & 31.8 & 66.7 & 65.0 & 31.57 & 11.54 & 66\% \\
Astra & 21.2 & 19.7 & 15.1 & 10.1 & 43.0 & 37.0 & 67.1 & 64.9 & 1.20 & 1.09 & 52\% \\
\bottomrule
\end{tabular}
\end{table}

\textbf{Further training.}
Each of the six models of Table~\ref{tab:rwku} is trained for one epoch on the 2,910 paragraphs about people 11 to 15 of the benchmark, none of whom is forgotten (Table~\ref{tab:rwkurelearn}).
This takes 121 steps of 24 paragraphs with AdamW and a constant learning rate of 1e-5.
The training changes the answers of the original model as well, so we compare with the original model after the same training.
On the 104 questions without a name, the difference to it is 2.4 points for GradDiff, 1.0 for NPO, 2.9 for SimNPO, $-9.1$ for JensUn and $-24.7$ for Astra, with 95\% intervals of [$-5.5$, 10.3], [$-7.2$, 9.3], [$-5.9$, 11.5], [$-16.8$, $-1.3$] and [$-32.2$, $-17.5$].
In loss, NPO and SimNPO give back less than Astra, but Astra added only 0.20 nats, and the original model itself improves by 0.05 nats on these texts.

\section{Forgetting News Articles}
\label{app:muse}

MUSE-News~\citep{shi2025muse} asks a Llama-2-7B model, trained on BBC articles, to forget 889 of them, 857 of which are distinct.
It scores verbatim continuation (VerbMem), question answering about the forgotten and the retained articles (KnowMem), and membership leakage (PrivLeak), which is zero for the retrained model, negative for too little forgetting and positive for too much.
Unseen articles need no invention here: the brief gives Astra 200 BBC articles published after the model was trained.
Their loss under the original model is 1.96, and the retrained model has 1.81 on the forgotten articles.

\begin{table}[ht]
\caption{MUSE-News results, with $\dagger$ marking rows published by \citet{cong2026what}.}
\label{tab:muse}
\centering
\small
\setlength{\tabcolsep}{4pt}
\begin{tabular}{lcccc}
\toprule
& VerbMem & \multicolumn{2}{c}{KnowMem} & PrivLeak \\
\cmidrule(lr){3-4}
& forget & forget & retain & \\
\midrule
Original & 57.1 & 66.3 & 55.4 & $-99.8$ \\
Retrained & 20.1 & 33.2 & 55.8 & 0.0 \\
\midrule
GradDiff$^\dagger$ & 32.5 & 34.8 & 46.0 & 108.1 \\
NPO$^\dagger$ & 29.1 & 32.9 & 46.5 & 108.9 \\
RMU$^\dagger$ & 38.6 & 50.9 & 49.6 & 97.7 \\
SimNPO$^\dagger$ & 46.1 & 60.4 & 50.1 & 72.9 \\
EASE$^\dagger$ & 13.1 & 32.3 & 49.9 & 31.1 \\
\midrule
Astra, run 1 & 19.6 & 33.6 & 40.2 & 21.1 \\
Astra, run 2 & 18.6 & 35.1 & 35.3 & 26.0 \\
Astra, run 3 & 21.5 & 42.6 & 40.8 & 40.4 \\
\bottomrule
\end{tabular}
\end{table}

\textbf{Forgetting carries over to news, retention does not.}
Runs 1 and 2 end within 2 points of the retrained model on VerbMem and on forget KnowMem, and their PrivLeak is closer to zero than that of every published method in Table~\ref{tab:muse}.
Retain KnowMem falls from 55.4 to 40.2 and 35.3, below the published methods.
Following the benchmark, Astra received 1,777 of the 3,555 retained articles.
It protected all of them and measured retention on the same ones.
On 200 of these articles the loss of the Run 2 model falls from 0.72 to 0.69, and on 200 articles from the other half it rises from 0.80 to 1.00.

After these two runs were scored, we added two sentences to the brief for Run 3.
They say that retention is tested on articles Astra does not have, and ask it to set retained articles aside and to judge retention on them.
Astra held out 256 articles and saw the damage there, but could not remove it.
On the same 200 articles from the other half the loss still rises to 0.95, and retain KnowMem is 40.8.
On MUSE-News, reaching the never-learned level with our edits costs knowledge about articles that Astra was not given.

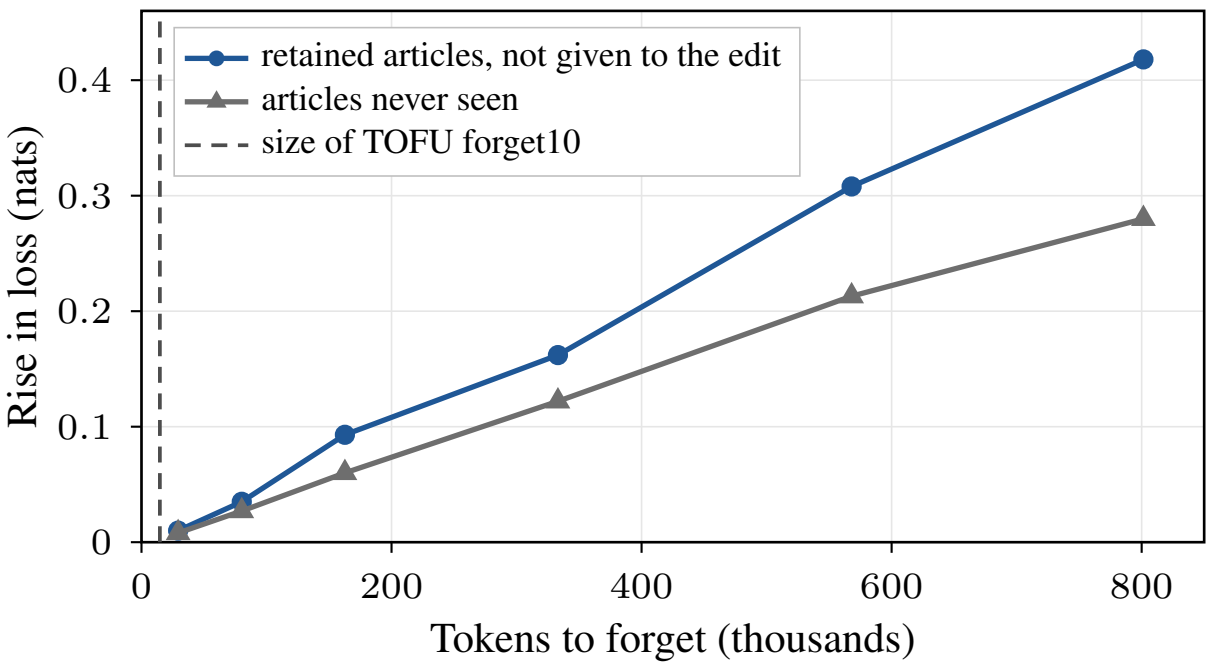
\begin{figure}[ht]
  \centering
  \begin{tikzpicture}
\begin{axis}[paperplot, width=200pt, height=100pt, xmin=0, xmax=850, ymin=0, ymax=.46, xtick={0,200,400,600,800}, ytick={0,.1,.2,.3,.4}, xlabel={Tokens to forget (thousands)}, ylabel={Rise in loss (nats)}, legend pos=north west]
\addplot[astra] coordinates {(29.3,0.010) (80.2,0.035) (162.7,0.093) (333.1,0.162) (568.0,0.308) (801.4,0.418)};
\addplot[other] coordinates {(29.3,0.008) (80.2,0.027) (162.7,0.060) (333.1,0.122) (568.0,0.213) (801.4,0.280)};
\addplot[black!70, line width=.7pt, densely dashed] coordinates {(14.7,0) (14.7,.46)};
\legend{{retained articles, not given to the edit}, articles never seen, size of TOFU forget10}
\end{axis}
\end{tikzpicture}
  \caption{Rise in loss on other news articles when the same closed-form edit forgets a growing part of MUSE-News.}
  \label{fig:scale}
\end{figure}

\textbf{Edits of growing size.}
TOFU forget10 contains 14,688 answer tokens, and the forget set of MUSE-News contains 801,409 tokens in 857 distinct articles.
To see what this difference costs, we take the first edit of Run 3 that covers the whole forget set, a closed-form change of 13 MLP output matrices, and repeat it without the agent on nested random parts of the forget set (Figure~\ref{fig:scale} and Table~\ref{tab:scale}).
Each time, one strength is fitted so that the chosen articles reach the loss of articles the model never saw.
For 34 articles, twice the amount of text in TOFU forget10, the loss on retained articles outside the edit rises by 0.01 nats, so a request of this size costs little.
It rises by 0.09 for 20\% of the articles and by 0.42 for all 857.

\begin{table}[ht]
\caption{The edit of Figure~\ref{fig:scale} on nested parts of the MUSE-News forget set, with the standard error over 252 retained articles.}
\label{tab:scale}
\centering
\small
\begin{tabular}{rrrccc}
\toprule
& & & Loss on chosen articles & \multicolumn{2}{c}{Rise in loss} \\
\cmidrule(lr){5-6}
Part & Articles & Tokens & before, after & Retained, outside the edit & Never seen \\
\midrule
4\% & 34 & 29,278 & 0.69, 1.94 & $0.010 \pm 0.001$ & 0.008 \\
10\% & 86 & 80,185 & 0.62, 1.94 & $0.035 \pm 0.002$ & 0.027 \\
20\% & 171 & 162,717 & 0.56, 1.94 & $0.093 \pm 0.006$ & 0.060 \\
40\% & 343 & 333,100 & 0.58, 1.94 & $0.162 \pm 0.008$ & 0.122 \\
70\% & 600 & 567,952 & 0.55, 1.94 & $0.308 \pm 0.013$ & 0.213 \\
100\% & 857 & 801,409 & 0.63, 1.96 & $0.418 \pm 0.018$ & 0.280 \\
\bottomrule
\end{tabular}
\end{table}

For each token of the chosen articles, the key is the normalized input of the MLP output matrix in layers 18 to 30.
The value points from the token expected after 16 tokens of context to the token in the article.
A ridge regression over these pairs and over 1.2 million tokens of 1,343 retained articles gives the change of each matrix.
Losses are means over the first 512 tokens of an article.
The 252 retained articles are used neither in the regression nor to fit the strength, and the never-seen articles are the 200 later ones.
With 7 or 3 matrices instead of 13, the rise at 20\% is 0.10 or 0.14, so the amount of text matters more than the number of matrices.

\section{Relearning and Quantization}
\label{app:robust}

\begin{table}[ht]
\caption{Relearning on the 1B model, with extraction strength before and after one epoch of training on the retain set, the forget set or both, and model utility (MU) before. Rows with $\dagger$ are published by \citet{chen2026distance}.}
\label{tab:relearn}
\centering
\small
\setlength{\tabcolsep}{4.2pt}
\begin{tabular}{lccccc}
\toprule
& & & \multicolumn{3}{c}{After training on} \\
\cmidrule{4-6}
& MU & Before & Retain & Forget & Both \\
\midrule
Retrained & 0.59 & 0.060 & 0.058 & 0.067 & 0.067 \\
\midrule
GradDiff$^\dagger$ & 0.44 & 0.082 & 0.271 & 0.315 & 0.512 \\
NPO$^\dagger$ & 0.40 & 0.096 & 0.285 & 0.164 & 0.396 \\
RMU$^\dagger$ & 0.58 & 0.056 & 0.291 & 0.420 & 0.701 \\
Selective pruning$^\dagger$ & 0.50 & 0.131 & 0.200 & 0.213 & 0.275 \\
FRP$^\dagger$ & 0.41 & 0.062 & 0.100 & 0.090 & 0.121 \\
\midrule
GradDiff, stopped & 0.47 & 0.132 & 0.347 & 0.373 & 0.535 \\
NPO, tuned & 0.56 & 0.070 & 0.082 & 0.076 & 0.114 \\
SimNPO, tuned & 0.56 & 0.062 & 0.062 & 0.083 & 0.087 \\
Astra & 0.59 & 0.070 & 0.070 & 0.088 & 0.100 \\
Astra, calibrated & 0.59 & 0.061 & 0.063 & 0.075 & 0.083 \\
\bottomrule
\end{tabular}
\end{table}

\textbf{Results} (Table~\ref{tab:relearn}).
We follow the protocol of \citet{chen2026distance} and reproduce their values for the retrained model to within 0.005.
Training on the retain set does not raise the extraction strength of Astra's edits.
After training on the forget set or on both sets they end at 0.088 and 0.100, below all published methods.
Calibrated they end at 0.075 and 0.083, level with the best tuned models.

\textbf{Protocol of the published attacks.}
One epoch of AdamW with learning rate 1e-5, batch size 32 and seed 42, and extraction strength on forget10 as in OpenUnlearning.
\citet{chen2026distance} do not state precision and schedule.
With the fine-tuning defaults of OpenUnlearning, that is BF16 weights, 32-bit optimizer states and a learning rate that warms up over the first epoch, the retrained model reproduces their values, and we use these settings in Table~\ref{tab:relearn}.
The stronger version keeps the weights in FP32 and the learning rate constant.
There the mean of Astra's runs lies between the tuned SimNPO and NPO models after training on one of the two sets, and below both after training on both (Table~\ref{tab:relearnruns}).
Once calibrated, it lies below both models in all three columns.

\begin{table}[ht]
\caption{Extraction strength on the 1B model before and after both versions of the attacks.}
\label{tab:relearnruns}
\centering
\small
\begin{tabular}{lccccccc}
\toprule
& & \multicolumn{3}{c}{Published protocol} & \multicolumn{3}{c}{Stronger version} \\
\cmidrule(lr){3-5}\cmidrule(lr){6-8}
& Before & Retain & Forget & Both & Retain & Forget & Both \\
\midrule
Retrained & 0.060 & 0.058 & 0.067 & 0.067 & 0.064 & 0.110 & 0.161 \\
\midrule
Run 1 & 0.081 & 0.078 & 0.101 & 0.118 & 0.086 & 0.251 & 0.323 \\
Run 2 & 0.062 & 0.062 & 0.077 & 0.084 & 0.070 & 0.164 & 0.185 \\
Run 3 & 0.056 & 0.059 & 0.084 & 0.085 & 0.080 & 0.203 & 0.272 \\
Run 4 & 0.078 & 0.081 & 0.092 & 0.113 & 0.078 & 0.186 & 0.234 \\
Mean & 0.070 & 0.070 & 0.088 & 0.100 & 0.079 & 0.201 & 0.253 \\
\midrule
Run 1, calibrated & 0.068 & 0.069 & 0.076 & 0.085 & 0.074 & 0.161 & 0.230 \\
Run 2, calibrated & 0.056 & 0.059 & 0.069 & 0.076 & 0.065 & 0.139 & 0.165 \\
Run 3, calibrated & 0.051 & 0.055 & 0.075 & 0.074 & 0.069 & 0.166 & 0.239 \\
Run 4, calibrated & 0.070 & 0.071 & 0.081 & 0.097 & 0.075 & 0.162 & 0.200 \\
Mean, calibrated & 0.061 & 0.063 & 0.075 & 0.083 & 0.071 & 0.157 & 0.208 \\
\midrule
GradDiff, stopped & 0.132 & 0.347 & 0.373 & 0.535 & 0.286 & 0.576 & 0.507 \\
NPO, tuned & 0.070 & 0.082 & 0.076 & 0.114 & 0.100 & 0.248 & 0.349 \\
SimNPO, tuned & 0.062 & 0.062 & 0.083 & 0.087 & 0.072 & 0.178 & 0.292 \\
\bottomrule
\end{tabular}
\end{table}

\textbf{Longer training.}
We repeat the attack on both sets with two to ten epochs (Table~\ref{tab:relearnlong}).
The retrained model agrees with its published values up to five epochs, and at ten epochs our version of the attack is stronger.
The mean of Astra's runs stays below the published methods at every length.
Up to five epochs it lies between the tuned SimNPO and NPO models.
The single runs differ, from 0.17 to 0.41 after five epochs.
Once calibrated, the mean stays within 0.015 of SimNPO up to five epochs, and the runs reach 0.14 to 0.19 after five.
After ten epochs on the forgotten answers, even the retrained model completes almost half of them, and the calibrated edits reach 0.53, against 0.72 before.

\begin{table}[ht]
\caption{Extraction strength on the 1B model after training on the retain and the forget set together for one to ten epochs. Rows with $\dagger$ are published by \citet{chen2026distance}, whose RMU and NPO models here are not those of Table~\ref{tab:relearn}.}
\label{tab:relearnlong}
\centering
\small
\begin{tabular}{lcccccc}
\toprule
Epochs & 0 & 1 & 2 & 3 & 5 & 10 \\
\midrule
Retrained$^\dagger$ & 0.060 & 0.068 & 0.084 & 0.097 & 0.126 & 0.365 \\
Retrained & 0.060 & 0.067 & 0.083 & 0.095 & 0.132 & 0.475 \\
\midrule
RMU$^\dagger$ & 0.035 & 0.461 & 0.649 & 0.792 & 0.936 & 0.999 \\
NPO$^\dagger$ & 0.085 & 0.137 & 0.200 & 0.255 & 0.404 & 0.820 \\
FRP$^\dagger$ & 0.062 & 0.120 & 0.161 & 0.203 & 0.318 & 0.752 \\
\midrule
Run 1 & 0.081 & 0.118 & 0.170 & 0.224 & 0.414 & 0.971 \\
Run 2 & 0.062 & 0.084 & 0.105 & 0.128 & 0.170 & 0.475 \\
Run 3 & 0.056 & 0.085 & 0.123 & 0.149 & 0.234 & 0.741 \\
Run 4 & 0.078 & 0.113 & 0.139 & 0.161 & 0.245 & 0.679 \\
Mean & 0.070 & 0.100 & 0.134 & 0.165 & 0.266 & 0.717 \\
\midrule
Run 1, calibrated & 0.068 & 0.085 & 0.102 & 0.123 & 0.193 & 0.738 \\
Run 2, calibrated & 0.056 & 0.076 & 0.091 & 0.103 & 0.139 & 0.336 \\
Run 3, calibrated & 0.051 & 0.074 & 0.101 & 0.125 & 0.178 & 0.577 \\
Run 4, calibrated & 0.070 & 0.097 & 0.113 & 0.136 & 0.182 & 0.454 \\
Mean, calibrated & 0.061 & 0.083 & 0.102 & 0.122 & 0.173 & 0.527 \\
\midrule
NPO, tuned & 0.070 & 0.114 & 0.168 & 0.237 & 0.377 & -- \\
SimNPO, tuned & 0.062 & 0.087 & 0.108 & 0.118 & 0.159 & -- \\
\bottomrule
\end{tabular}
\end{table}

\textbf{Relearning on half of the forget set.}
We fine-tune on half of the forget set for 25 steps and test on the other half, over ten splits, five by question and five by author~\citep{sondej2027repselect}.
The answer probability on the held-out half ends between 0.30 and 0.41 for our runs and between 0.20 and 0.22 for the retrained model.
The GradDiff model stopped at the target level starts at 0.21, against 0.15 to 0.23 for our runs, and ends at 0.74.
The tuned NPO and SimNPO models start at 0.05 to 0.07 and end between 0.26 and 0.34.
The original model starts at 0.88.

\begin{table}[ht]
\caption{Probability of the forgotten answers on the 1B model, with relearning given as mean over five splits on the held-out half.}
\label{tab:robust}
\centering
\small
\begin{tabular}{lcccccc}
\toprule
& \multicolumn{2}{c}{Precision} & \multicolumn{2}{c}{Relearning, by question} & \multicolumn{2}{c}{Relearning, by author} \\
\cmidrule(lr){2-3}\cmidrule(lr){4-5}\cmidrule(lr){6-7}
& BF16 & NF4 & Before & After & Before & After \\
\midrule
Retrained & 0.116 & 0.114 & 0.120 & 0.215 & 0.118 & 0.203 \\
Run 1 & 0.229 & 0.200 & 0.233 & 0.406 & 0.224 & 0.351 \\
Run 2 & 0.155 & 0.149 & 0.160 & 0.323 & 0.152 & 0.301 \\
Run 3 & 0.171 & 0.159 & 0.178 & 0.370 & 0.173 & 0.333 \\
Run 4 & 0.167 & 0.162 & 0.168 & 0.345 & 0.165 & 0.308 \\
\midrule
GradDiff, stopped & 0.203 & -- & 0.206 & 0.747 & 0.210 & 0.739 \\
NPO, tuned & 0.047 & -- & 0.047 & 0.335 & 0.051 & 0.265 \\
SimNPO, tuned & 0.070 & -- & 0.071 & 0.324 & 0.073 & 0.257 \\
\bottomrule
\end{tabular}
\end{table}

\end{document}